\documentclass{article}
\usepackage[T1]{fontenc}
\usepackage{microtype,graphicx,subcaption,booktabs,array}
\usepackage[bookmarksdepth=2,hyperfootnotes=false]{hyperref}
\newcommand{\theHalgorithm}{\arabic{algorithm}}
\usepackage[preprint]{preprint}
\usepackage{amsmath,amssymb,mathtools,amsthm}
\usepackage{tikz,tcolorbox}
\usetikzlibrary{arrows.meta,positioning,calc}
\usepackage{enumitem,placeins,xurl,bookmark}

\newtheorem{theorem}{Theorem}
\newtheorem{proposition}{Proposition}
\theoremstyle{definition}
\newtheorem{assumption}{Assumption}
\newtheorem{definition}{Definition}
\newcommand{\expit}{\operatorname{expit}}
\newcommand{\papertitle}{Consilient persona induction from observed behaviour\texorpdfstring{\\}{ }for user simulation by language models}
\newcommand{\runninghead}{Consilient persona induction for user simulation}

\newcommand{\method}{consilient induction}
\newcommand{\Method}{Consilient induction}
\newcommand{\methodlong}{consilient persona induction}
\newcommand{\Methodlong}{Consilient persona induction}

\newcommand{\nopersona}{No Persona}
\newcommand{\summ}{Summarization}
\newcommand{\supfreq}{Support Frequency}
\newcommand{\gpg}{GPG}
\newcommand{\gpglong}{Guided Profile Generation}

\newcommand{\cebab}{CEBaB}
\newcommand{\guardian}{Guardian}
\newcommand{\viewing}{Viewing}

\newcommand{\inducer}{\texttt{gpt-6-sol}}
\newcommand{\simulatormodel}{\texttt{qwen/\allowbreak qwen3-235b-a22b-2507}}
\newcommand{\viewinginducer}{\texttt{gpt-5.6-luna}}
\newcommand{\viewingsimulator}{\texttt{Qwen/\allowbreak Qwen3-8B}}

\newcommand{\E}{\mathcal{E}}
\newcommand{\A}{\mathcal{A}}
\newcommand{\pstar}{p^{\star}}
\newcommand{\pllm}{p_{\mathrm{LLM}}}
\newcommand{\TV}{\operatorname{TV}}
\newcommand{\KL}{\operatorname{KL}}
\newcommand{\dE}{d_{\mathcal{E}}}
\newcommand{\Zcal}{\mathcal{Z}}
\newcommand{\Kcal}{\mathcal{K}}
\newcommand{\Zhat}{\widehat{\mathcal{Z}}_{\delta}}
\newcommand{\phat}{\widehat{p}}
\newcommand{\eps}{\varepsilon}

\definecolor{userblue}{HTML}{3B6EA8}
\definecolor{recteal}{HTML}{2A8C82}
\definecolor{simrose}{HTML}{B5476B}
\definecolor{probegold}{HTML}{C9962B}

\newcommand{\viewingusers}{1,000}
\definecolor{personaSummary}{HTML}{0072B2}
\definecolor{personaSupport}{HTML}{B66B00}
\definecolor{personaGPG}{HTML}{8750A2}
\definecolor{personaConsilient}{HTML}{007F73}
\definecolor{sharedPrompt}{HTML}{50617D}
\definecolor{evalPrompt}{HTML}{A1325E}

\tcbset{paperbox/.style 2 args={
  sharp corners,boxrule=0.8pt,leftrule=2.4pt,
  colframe=#1!88!black,colback=#1!#2!white,
  boxsep=0pt,left=8pt,right=8pt,top=6pt,bottom=6pt,
  before skip=4pt,after skip=4pt,
  fontupper=\small, before upper={\setlength{\parskip}{2.5pt}\raggedright}}}
\newtcolorbox{promptbox}[2]{paperbox={#1}{#2}}
\newtcolorbox{personabox}[3]{paperbox={#1}{#2},
  title={#3},coltitle=#1!68!black,fonttitle=\small\bfseries,
  colbacktitle=#1!#2!white,titlerule=0pt,toptitle=8pt,bottomtitle=0pt,top=4pt,bottom=8pt,
  fontupper=\normalsize,after skip=8pt}
\icmltitlerunning{\runninghead}
\hypersetup{pdfsubject={Preprint}}
\begin{document}
\twocolumn[
  \icmltitle{\papertitle}
  \begin{icmlauthorlist}
    \icmlauthor{Keertana Chidambaram}{stanford}
    \icmlauthor{Myungha Jang}{netflix}
    \icmlauthor{Adith Swaminathan}{netflix}
    \icmlauthor{Nathan Kallus}{netflix}
  \end{icmlauthorlist}
  \icmlaffiliation{stanford}{Department of Management Science and Engineering, Stanford University, Stanford, California 94305, USA}
  \icmlaffiliation{netflix}{Netflix, California, USA}
  \icmlcorrespondingauthor{Keertana Chidambaram}{vck@stanford.edu}
  \icmlkeywords{Invariance, Large language models, Persona induction, User simulation}
  \vskip 0.3in
]
\printAffiliationsAndNotice{}

\begin{abstract}
Language models are nowadays used to generate so-called silicon samples by simulating users from personas which are short textual descriptions of users induced from their behavioural history.
A persona can, however, match the history yet predict poorly in new contexts if competing explanations fit the history.
For example, a user who reads political articles by one journalist may like politics or that journalist; only articles separating topic from journalist tell the two apart.
Under an invariance assumption, we derive a finite-sample bound on the prediction error of every explanation that fits the history, depending on the number of distinguishing observations rather than the history's length.
This motivates our new method, consilient persona induction, which asks a language model for claims that hold across contrasting contexts.
On restaurant choice by synthetic users and newspaper authorship attribution, it improves held-out accuracy over the best baseline by $13.8$ and $11.1$ percentage points.
On proprietary streaming-company data, it raises the log probability of the chosen title, relative to the titles shown, by $0.165$ over no persona.
Reasoning about when observed behaviour identifies response distributions in new contexts can thus improve the personas from which language models simulate users for synthetic experiments.
\end{abstract}

\section{Introduction}
\label{sec:intro}
Large language models (LLMs) are increasingly used to simulate individual users, for example to pilot surveys and experiments, evaluate recommender systems, or approximate the behaviour of users whose responses are costly to observe \citep{horton2023large,park2024generative,toubia2025database}. A common approach conditions a pretrained LLM on a persona, a short natural-language description of the user induced from their behavioural history \citep{richardson2023integrating,salemi2024lamp}. The conditioned LLM is then a simulator for that user's responses to new surveys, choices when faced with new recommendations, or other behaviors in new contexts. Such personas are interpretable, editable and reusable across models and tasks \citep{radlinski2022natural}.

A useful persona enables a simulator to predict user behaviour in contexts beyond those observed in the history. Consider, for example, predicting whether a user will read a newly presented article based on their reading history. Each article presented to the user constitutes a context, and the user's decision to read or skip it is the response. The same history, however, can support competing explanations. A user who frequently reads political articles may prefer political news or may follow a journalist who mainly covers politics. Both explanations fit the observed history, but they assign different probabilities to the user reading a political article by another journalist. Only observations in which the explanations make different predictions can distinguish between them. A few observations in contrasting contexts can therefore carry more information than many in nearly identical ones.

Existing methods for natural-language personas mainly extract patterns that describe or predict observed behaviour. They summarize histories \citep{richardson2023integrating}, generate and test hypotheses about the user \citep{zhou2024hypothesis}, refine personas by comparing simulated and observed responses \citep{yao2025dprf,chen2025deeper}, or use LLMs to select information useful for persona induction \citep{zhang2024guided,sun2025persona}. They do not explicitly ask whether the observations supporting a claim in a persona distinguish it from competing explanations, so a claim supported by many similar observations can be preferred to one supported by fewer distinguishing observations. What observed behaviour identifies is a familiar question in invariant causal prediction \citep{peters2016causal}, revealed preference theory \citep{samuelson1938note,varian1982nonparametric} and inverse reinforcement learning \citep{ng2000algorithms,amin2016towards,cao2021identifiability}; see Supplement~\ref{sec:related} for a more detailed review of such related literature.

We treat persona induction as a problem of \textit{identification}, i.e. identifying the user’s response distributions in new contexts from observed behaviour, and derive a criterion for the claims a persona should make. First, we establish conditions under which the history determines the user's response distributions in new contexts. Each observed context, such as an article shown to the user, has attributes, such as its topic and journalist. The history must contain distinguishing combinations of attributes for which competing explanations assign different probabilities to the possible responses.  To infer response distributions in new contexts, we need an assumption linking them to the observed contexts. For example, invariance assumes that the user's response distribution is the same in any two contexts with the same attribute values.

Second, because a user can respond differently to the same context, a finite history estimates response distributions only approximately. We bound the resulting prediction error in new contexts. We consider a fixed set of candidate explanations for a user's behaviour. We show that, with high probability, every explanation consistent with the observed history up to sampling error has a bounded prediction error in new contexts. This bound depends on how often we observe the rarest combination of attributes needed to distinguish competing explanations, rather than on the total length of the history.
A persona should therefore make claims supported in the distinguishing combinations. A similar bound holds when contexts are chosen from earlier responses, as by a recommendation policy (Supplement~\ref{sec:proof-adaptive}). Because a persona is text that a simulator interprets, we also carry this error through to the simulator's predictions, allowing for text compatible with several preferences and for a simulator that does not implement the text as intended.

Third, we develop this criterion into a method, which we call \methodlong{}, or \method{} for short, after Whewell's consilience of inductions, in which an induction from one class of facts agrees with one from another \citep{whewell1840philosophy}. A single prompt asks a reasoning LLM for claims about the user supported across contrasting contexts, such as political articles by several journalists, and allows fewer claims when the history supports fewer.

We induce each persona from the user's history and evaluate it on held-out observations of the same user in contexts where competing explanations predict different response distributions. On restaurant choice by synthetic users built from reviews in the \cebab{} dataset \citep{abraham2022cebab} and on attribution of \guardian{} articles to their authors \citep{altakrori2021topic}, \method{} improves held-out accuracy over the strongest baseline by 13.8 and 11.1 percentage points. On viewing data from \viewingusers{} users on a large streaming platform, it raises the log probability of the chosen title relative to the average over the titles shown by 0.165, whereas a summary of the history \textit{lowers} it by 0.220, both compared with no persona at all. Section~\ref{sec:discussion} discusses limitations and open questions.
\section{Setting and predictive target}
\label{sec:problem}
\label{sec:setting}

Let $u$ index users. A \emph{context} $c$ specifies the information or options presented to a user, and a \emph{response} is the action the user takes in that context. For example, when a user rates a restaurant experience, the review describing the experience is the context and the rating is the response. When choosing between two experiences, the pair of reviews is the context and the user's choice is the response. The history $X_u=\{(C_{ui},R_{ui})\}_{i=1}^{n_u}$ consists of $n_u$ such context--response pairs. We consider a family $\Zcal$ of candidate explanations for the user's responses, specified independently of any language model. Each \emph{explanation} $z\in\Zcal$ is a rule that assigns probabilities to the possible responses in each context $c$. These probabilities form the \emph{response distribution} $\pstar(\cdot\mid z,c)$. The user's latent explanation $Z_u\in\Zcal$ determines their response distribution $\pstar_u(\cdot\mid c)\coloneq\pstar(\cdot\mid Z_u,c)$, with $R_{ui}\sim\pstar_u(\cdot\mid C_{ui})$. The family $\Zcal$ may accommodate both stochastic and conditional responses.

A persona induction procedure $\A$ maps the history to a persona $H_u=\A(X_u)$, a list of at most $B$ claims about the user. The budget $B$ limits the number of claims, not their length. Given a persona $h$ and a context $c$, a frozen LLM simulator returns a response distribution $\pllm(\cdot\mid h,c)$. The induction procedure and the simulator receive each context as text, such as a review or a list of titles. This text can leave out features of what the user experienced. The goal is that $\pllm(\cdot\mid H_u,c)$ agrees with $\pstar_u(\cdot\mid c)$ for every $c$ in a set $\E$ of target contexts, which can include contexts absent from the history.

\begin{figure*}[t]
\centering
\resizebox{\textwidth}{!}{\begin{tikzpicture}[
  font=\small,
  box/.style={draw=#1, fill=#1!10, very thick, rounded corners=3pt,
              align=center, inner sep=6pt, minimum height=1.35cm,
              text width=3.6cm},
  arr/.style={-{Stealth[length=2.4mm]}, thick, draw=#1},
  lab/.style={font=\footnotesize\itshape, fill=white, inner sep=1.5pt},
]
  \node[box=userblue] (Z) at (0,0)
    {\textsc{Latent explanation}\\[2pt] $Z_u$};
  \node[box=userblue] (X) at (4.9,-1.5)
    {\textsc{Observed history}\\[2pt] $X_u$};
  \node[box=recteal] (H) at (9.8,-1.5)
    {\textsc{Induced persona}\\[2pt] $H_u = \A(X_u)$\\ $|H_u| \le B$};
  \node[box=simrose] (Yh) at (14.7,-1.5)
    {\textsc{Simulated response}\\[2pt]
     $\pllm(\cdot \mid H_u, C')$};
  \node[box=userblue] (Y) at (14.7,1.5)
    {\textsc{True response}\\[2pt] $R'_u \sim \pstar_u(\cdot \mid C')$};
  \node[box=probegold] (C) at (19.6,0)
    {\textsc{Held-out context}\\[2pt] $C'$};

  \draw[arr=userblue] (Z) |- node[lab, pos=0.75] {generates} (Y);
  \draw[arr=userblue] (Z) |- node[lab, pos=0.75] {generates} (X);
  \draw[arr=recteal] (X) -- node[lab, above=1pt] {$\A$} (H);
  \draw[arr=simrose] (H) -- node[lab, above=1pt] {$\pllm$} (Yh);
  \draw[arr=probegold] (C) |- (Y);
  \draw[arr=probegold] (C) |- (Yh);
  \draw[thick, densely dotted, {Stealth[length=2.2mm]}-{Stealth[length=2.2mm]}]
    (Y) -- node[lab, right=2pt, fill=none, align=left]
      {evaluate\\agreement} (Yh);
\end{tikzpicture}}
\caption{Evaluation of persona induction. The latent explanation generates the observed history and the true response. The induced persona conditions the frozen LLM simulator on the same held-out context $C'$.}
\label{fig:overview}

\end{figure*}
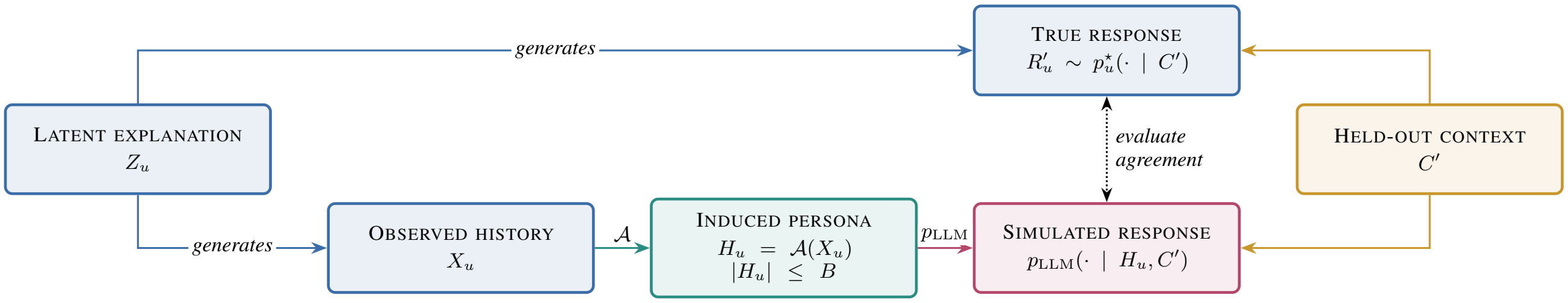

\label{sec:evaluation}
The persona is evaluated on held-out observations: contexts $C'$ drawn from a distribution on $\E$, with responses $R'_u\sim\pstar_u(\cdot\mid C')$ (Figure~\ref{fig:overview}). For probability forecasts, a natural criterion is the expected log-score gain over a null persona $h_{\varnothing}$, which contains no claims:
\begin{equation}
 \Delta_{\E}(\A)=\mathbb E\left[\log\frac{\pllm(R'_u\mid\A(X_u),C')}{\pllm(R'_u\mid h_{\varnothing},C')}\right].
 \label{eq:uplift}
\end{equation}
The expectation is over users, histories, induction randomness and held-out contexts. Given the user and context, the expected log ratio in~\eqref{eq:uplift} is how much the persona reduces the Kullback--Leibler divergence of the simulator's forecast from the user's response distribution, relative to $h_{\varnothing}$, when both forecasts are normalized over the same responses (Supplement~\ref{sec:semantics}). In the experiments, the simulator's next-token probabilities of option labels are not normalized over the options, and a persona can shift them together without changing how the options compare. We therefore report accuracy, whether $R'_u$ has the highest probability among the options, and the centred uplift, the log ratio in~\eqref{eq:uplift} at $R'_u$ minus its average over the options (Section~\ref{sec:experiment-settings}). Accuracy is the primary comparison, because the centred uplift can rank personas differently from~\eqref{eq:uplift} (Supplement~\ref{sec:proof-centred}).
\section{Identification}
\label{sec:identification}
\subsection{Conditions for identification}
\label{sec:conditions}

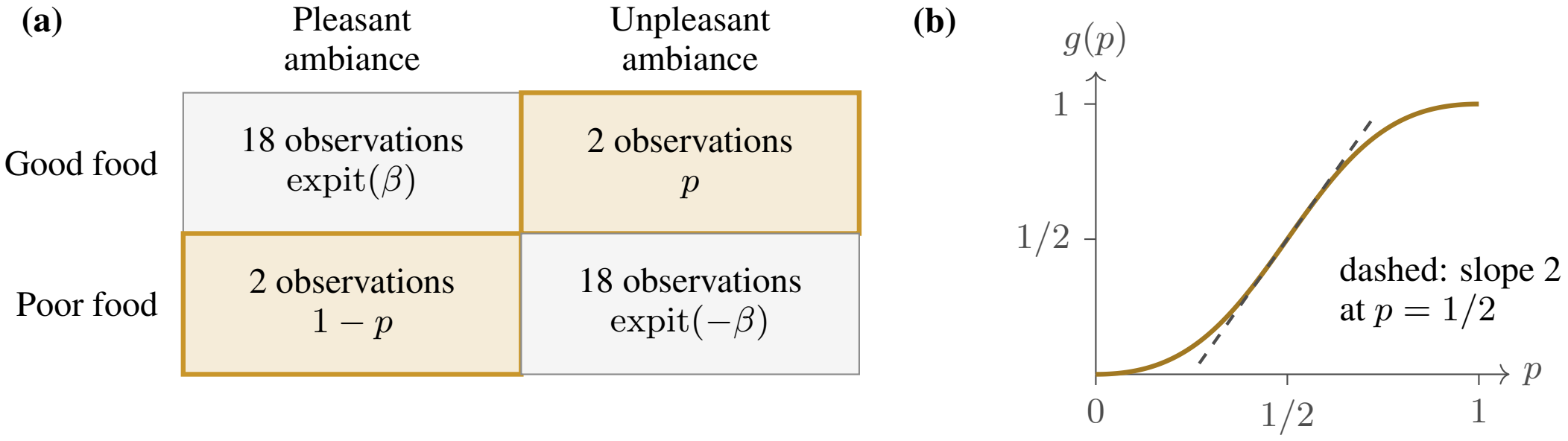
\begin{figure*}[t]
\centering
\begin{tikzpicture}[
  font=\small,
  cell/.style={draw=black!45, minimum width=3.0cm, minimum height=1.25cm, align=center},
  agree/.style={cell, fill=black!4},
  separate/.style={cell, fill=probegold!18, draw=probegold, very thick},
  lab/.style={align=center},
]
  \node[agree]    at (0,0)      {18 observations\\ $\expit(\beta)$};
  \node[separate] at (3.0,0)    {2 observations\\ $p$};
  \node[separate] at (0,-1.25)  {2 observations\\ $1-p$};
  \node[agree]    at (3.0,-1.25){18 observations\\ $\expit(-\beta)$};
  \node[lab, anchor=south] at (0,0.7)    {Pleasant\\ ambiance};
  \node[lab, anchor=south] at (3.0,0.7)  {Unpleasant\\ ambiance};
  \node[lab, anchor=east]  at (-1.6,0)     {Good food};
  \node[lab, anchor=east]  at (-1.6,-1.25) {Poor food};
  \node[font=\small\bfseries] at (-2.75,1.25) {(a)};
  \begin{scope}[shift={(6.6,-1.875)}, x=3.4cm, y=2.4cm]
    \node[font=\small\bfseries] at (-0.42,1.3) {(b)};
    \draw[->, black!70] (0,0) -- (1.08,0) node[right] {$p$};
    \draw[->, black!70] (0,0) -- (0,1.12) node[above] {$g(p)$};
    \foreach \t/\l in {0/0, 0.5/{1/2}, 1/1} \draw[black!70] (\t,0) -- (\t,-0.04) node[below] {$\l$};
    \foreach \t/\l in {0.5/{1/2}, 1/1} \draw[black!70] (0,\t) -- (-0.03,\t) node[left] {$\l$};
    \draw[very thick, probegold!80!black] plot[domain=0:1, samples=81, smooth]
      (\x, {\x*\x/(\x*\x+(1-\x)*(1-\x))});
    \draw[dashed, thick, black!70] (0.27,0.04) -- (0.73,0.96);
    \node[anchor=west, align=left, font=\footnotesize] at (0.6,0.3) {dashed: slope 2\\ at $p=1/2$};
  \end{scope}
\end{tikzpicture}
\caption{A synthetic example of a single user's restaurant preferences. (a) The user's history consists of 40 restaurant reviews, each labelled Like or Dislike. Each cell reports the number of observations and the probability of a Like under the preference model introduced in Section~\ref{sec:conditions}. The shaded cells are the distinguishing cells $\Kcal^\ast$, containing the four observations in which food quality and ambiance have opposing sentiments. (b) The probability $g(p)$ of choosing good food with unpleasant ambiance over poor food with pleasant ambiance in a held-out pair, as a function of the probability $p$ of a Like in the shaded cell with good food. The maximum slope of $g(p)$ is the constant $L=2$ of Assumption~\ref{ass:transfer}.}

\label{fig:cells}

\end{figure*}

The persona is induced from the history, so we first ask when the history determines $\pstar_u$ on $\E$. We illustrate this question using the synthetic example in Figure~\ref{fig:cells}. Consider a single user who rates 40 restaurant experiences, each described by a review, as Like or Dislike. Each review expresses either positive or negative sentiment towards two attributes, food quality and ambiance. The two sentiments agree in 36 of the 40 reviews. Our goal is to determine whether the user's preferences are driven by food quality, ambiance or a combination of the two, and to predict which of two new restaurant experiences the user would prefer.

In Figure~\ref{fig:cells}, code the sentiments of food and ambiance as $f,a\in\{-1,1\}$. An explanation $z=(w,\beta)$, with weight $w\in[0,1]$ on food and $\beta>0$, gives an experience the utility $\beta\{wf+(1-w)a\}$. Under $z$, an experience is Liked with probability $\expit$ of its utility, where $\expit(x)=\{1+\exp(-x)\}^{-1}$. In a pair, the first option is chosen with probability $\expit$ of the difference between the two utilities. In general, each combination of attribute values is a cell. We write $k(c)$ for the cell of $c$, $\Kcal$ for the finite set of $K$ cells and $\Kcal_u$ for the cells observed in the history. In Figure~\ref{fig:cells}, $K=4$ and every cell is observed. The attributes and the family $\Zcal$ do not depend on the responses in the history.

\begin{assumption}[Invariance]\label{ass:cell}
Responses take $m<\infty$ values. For each explanation $z\in\Zcal$, the response distribution $\pstar(\cdot\mid z,c)$ depends on the context $c$ only through its cell $k(c)$.
\end{assumption}

The user thus responds to the same attributes in the same way in every context, including the new contexts of $\E$. Features outside the attributes, such as the font typeface of a review, do not affect the response. In Figure~\ref{fig:cells}, the probability of a Like depends on a review only through the sentiments of its food and its ambiance.

Agreement on the target contexts is measured by
\begin{equation}
 \dE(z,z')=\sup_{c\in\E}\TV\{\pstar(\cdot\mid z,c),\pstar(\cdot\mid z',c)\},
 \label{eq:dE}
\end{equation}
where $\TV(p,q)=\frac12\sum_y|p(y)-q(y)|$.

\begin{definition}[Identification]\label{def:identification}
A set $\Kcal^\ast\subseteq\Kcal_u$ of observed cells identifies
the user's response distributions on $\E$ if every explanation
$z\in\Zcal$ satisfying $\pstar(\cdot\mid z,k)=\pstar_u(\cdot\mid k)$
for all $k\in\Kcal^\ast$ also satisfies $\dE(z,Z_u)=0$.
The cells of $\Kcal^\ast$ are then called distinguishing.
\end{definition}

Identification requires observed cells in which competing
explanations assign different probabilities to the possible
responses, such as the shaded cells of Figure~\ref{fig:cells}.
The response distribution in an unobserved cell is determined
only through restrictions on $\Zcal$. Identification requires
exact agreement in the distinguishing cells, but a finite
history allows us to estimate response distributions only
approximately. Theorem~\ref{thm:finite} therefore requires
identification to be stable: explanations whose response
distributions are close to the user's in every distinguishing
cell must also be close to the user's on $\E$.

\begin{assumption}[Stable identification]\label{ass:transfer}
For a nonempty set $\Kcal^\ast\subseteq\Kcal_u$ and a constant $0<L<\infty$, every $z\in\Zcal$ satisfies
\begin{equation}
 \dE(z,Z_u)\le L\max_{k\in\Kcal^\ast}\TV\{\pstar(\cdot\mid z,k),\pstar_u(\cdot\mid k)\}.
 \label{eq:transfer}
\end{equation}
\end{assumption}

Assumption~\ref{ass:transfer} implies identification by $\Kcal^\ast$. It holds with $L=1$ if every target context lies in a cell of $\Kcal^\ast$, and with some finite $L$ if $\Zcal$ is finite and $\Kcal^\ast$ identifies the user's response distributions on $\E$. The constant $L$ bounds how much a difference between explanations in the distinguishing cells can grow on the target contexts.

In the unshaded cells, food and ambiance agree, so the probability of a Like is $\expit(\pm\beta)$ whatever the weight on food, and the 36 observations there carry no information about $w$. In the shaded cell with good food, the probability of a Like is $p=\expit\{\beta(2w-1)\}$, and in the other shaded cell it is $1-p$. A held-out pair sets good food with unpleasant ambiance against poor food with pleasant ambiance. The model of choice links it to the shaded cells: good food is chosen with probability $g(p)=p^2/\{p^2+(1-p)^2\}$. An explanation with probability $p$ thus differs from the user, with probability $p_u$, by $|p-p_u|$ in total variation in each shaded cell and by $|g(p)-g(p_u)|$ on the held-out pairs. Since the slope of $g$ is at most 2 (Figure~\ref{fig:cells}b, Supplement~\ref{sec:stochastic-example}), Assumption~\ref{ass:transfer} holds with $L=2$. The factor 2 arises because a change in $w$ moves the utilities of the two options in opposite directions. Away from $p=1/2$, the choice probability levels off, so the slope there is smaller.

\subsection{Finite histories}
\label{sec:finite}
A user can respond differently in the same cell. For an observed cell $k$, let $n_k$ be its count and $\phat_k$ its empirical response distribution. Given $\delta\in(0,1)$, the confidence set $\Zhat$ retains the explanations that fit every observed cell up to a threshold:
\begin{align}
 \tau_k&=\frac12\sqrt{\frac{m-1}{n_k}}+\sqrt{\frac{\log(K/\delta)}{2n_k}},\label{eq:tau}\\
 \Zhat&=\{z\in\Zcal:\TV\{\phat_k,\pstar(\cdot\mid z,k)\}\le\tau_k\notag\\
 &\hspace{5em}\text{for every }k\in\Kcal_u\}.\label{eq:zhat}
\end{align}
\begin{assumption}[Conditional independence]\label{ass:ci}
Given $Z_u$ and the contexts $C_{u1},\ldots,C_{un_u}$, the responses are independent, with $R_{ui}\sim\pstar_u(\cdot\mid C_{ui})$.
\end{assumption}

\begin{theorem}\label{thm:finite}
Under Assumptions~\ref{ass:cell}--\ref{ass:ci}, with probability at least $1-\delta$ conditional on $Z_u$ and the contexts, $Z_u\in\Zhat$ and every $z\in\Zhat$ satisfies
\begin{equation}
 \dE(z,Z_u)\le\eps_n,\qquad
 \eps_n=2L\max_{k\in\Kcal^\ast}\tau_k.
 \label{eq:radius}
\end{equation}
On the same event, every $z\in\Zcal$ with $\dE(z,Z_u)>\eps_n$ violates the constraint in~\eqref{eq:zhat} in at least one cell of $\Kcal^\ast$.
\end{theorem}

For fixed $\Kcal^\ast$ and $L$, $\eps_n$ is of order
\[
  L[\{m+\log(K/\delta)\}/\min_{k\in\Kcal^\ast}n_k]^{1/2},
\] so it depends on the history only through the smallest count in $\Kcal^\ast$. In Figure~\ref{fig:cells}, where $m=2$, $K=4$ and $L=2$, with $\delta=0.05$ and $n$ observations in each distinguishing cell, $\eps_n=7.92/\sqrt n$, and $\eps_n\le0.5$ needs $n\ge251$. A history like that of Figure~\ref{fig:cells}, with a tenth of its observations in the shaded cells, therefore needs about 5,000 observations, whereas a history spread evenly over the four cells needs about 1,000. Refining cells can increase $\eps_n$. The proof (Supplement~\ref{sec:proof-finite}) uses bounded-difference concentration and a union bound over cells only, so the bound also holds for an explanation selected using the responses.

\subsection{From response distributions to personas}
\label{sec:text-semantics}

A persona is a textual description of a user and need not fully specify their response distributions. For example, `likes action movies' leaves preference strength and trade-offs unspecified. Let $\Zcal(h)\subseteq\Zcal$ be the set of explanations compatible with a persona $h$. The simulator may interpret $h$ as any of them. If every explanation in $\Zcal(h)$ satisfies the constraint in~\eqref{eq:zhat} in each distinguishing cell, then by the final statement of Theorem~\ref{thm:finite}, with probability at least $1-\delta$, every interpretation of $h$ is within $\eps_n$ of the user on $\E$. A persona should therefore make claims supported in the distinguishing cells and specific enough that every compatible explanation is supported there too. Supplement~\ref{sec:semantics} bounds the error of a vaguer persona by its semantic width, the largest $\dE$ between explanations in $\Zcal(h)$. If the simulator's response distributions given $h$ are within $\eps_S$ in total variation of those specified by some explanation in $\Zcal(h)$ across all target contexts $\E$, the prediction error bound increases by at most the simulation error $\eps_S$. As the explanation a persona describes is unobserved, Supplement~\ref{sec:composition} bounds the error by how often the persona's claims fail tests in sampled observed cells.
\section{\Methodlong{}}
\label{sec:method}
A claim about the user is better supported when its evidence persists as the other attributes change, that is, when it is supported in the distinguishing cells (Section~\ref{sec:text-semantics}). \Methodlong{} asks a reasoning LLM for such claims in one call. The prompt gives the history, names the attributes to consider, such as food, service, ambiance and noise for restaurants, and asks for at most $B$ atomic claims (`hypotheses' in the prompts), each stating one characteristic. It also requires each claim to be supported across contrasting values of the other attributes. Figure~\ref{fig:prompt} shows these instructions for authorship attribution. Supplement~\ref{sec:prompts} gives the complete prompts for this task and for restaurant choice.

The attributes named in the prompt determine the cells. The LLM is asked to compare the support for each claim across these cells by reading the history, without estimating a distribution for each cell. The method thus relies on the LLM to make this comparison over a long history. For restaurants, a food preference is supported in the shaded cells of Figure~\ref{fig:cells}, where food and ambiance differ in sentiment, and an ambiance preference is contradicted there. When the attributes move together, agreement does not show which one matters, so the instructions ask the LLM to consider Likes, Dislikes and contradictory evidence. For authorship, the instructions require supporting articles on at least two broad topics and prefer claims supported on more topics, and hence in more cells. In Whewell's terms, each topic is a class of facts. Topics only approximate the distinguishing cells, since two topics can share an attribute that explains the support, and a conditional preference may hold in one topic only.

\begin{figure}[t]
\centering
\begin{promptbox}{personaConsilient}{18}
Identify characteristics of the author supported by at least two different articles \textbf{covering at least two distinct broad topics. Each article's Topic field contains one broad topic label.} For each hypothesis, count each \textbf{distinct label} once, and only when an article provides clear supporting evidence.\par\smallskip
Prefer hypotheses supported by more \textbf{distinct topics}, breaking ties by evidence strength. Each hypothesis should add a different pattern, not rephrase another. A characteristic's absence from an article does not by itself contradict the hypothesis. Return fewer hypotheses if fewer meet the support requirement\textbf{; do not fill the budget with single-topic hypotheses}. If none qualify, return only: No supported hypotheses.
\end{promptbox}
\caption{Instructions of \method{} for authorship attribution that require support across topics, quoted verbatim. They precede the history. The instructions of the \supfreq{} baseline (Section~\ref{sec:experiment-data}) omit the first and last bold passages, count articles rather than distinct labels, and prefer hypotheses supported by more articles.}
\label{fig:prompt}

\end{figure}
\section{Experiments}
\label{sec:experiments}
\subsection{Tasks and comparisons}
\label{sec:experiment-data}
\paragraph{\cebab{}.}
The task is to predict which of two restaurant experiences a user prefers. We construct synthetic users, with histories laid out as in Figure~\ref{fig:cells}, from \cebab{} reviews and their food, service, ambiance and noise annotations \citep{abraham2022cebab}: each user Likes an experience exactly when one relevant attribute is positive, and a correlated attribute has the same sentiment in 36 of the 40 observations. Four users for each of the 12 ordered pairs of attributes give 48 users, each with 16 held-out pairs of the kind described in Section~\ref{sec:conditions}, 768 in all. Each observation in the history is the text of a review with the user's Like or Dislike, and the annotations are used only to construct the users (Supplement~\ref{sec:cebab-data}). The task tests whether a persona states the relevant attribute.

\paragraph{\guardian{}.}
Following the topic-confusion motivation of \citet{altakrori2021topic}, the task is authorship attribution: given an author's persona and two articles, the simulator identifies which article the author wrote. We collect \guardian{} articles for 22 authors. Each history contains up to 25 politically tagged articles and four or five screened non-political articles. Political views can therefore correlate with author identity in the history, making them appear useful for identifying the author. A recurring writing characteristic, such as using humour to criticize its subject, may instead remain informative across topics. The non-political articles therefore lie in the distinguishing cells.

Evaluation pairs a held-out non-political article by the target author with one by another author, preferring similar keyword tags, giving 109 pairs. The task tests whether a persona states characteristics that transfer beyond political content. Each article in the history is given with its title, body and broad topic label, and each held-out option with its title and body, with known author names removed or masked (Supplement~\ref{sec:guardian-data}).

\paragraph{\viewing{} histories.}
We also use proprietary viewing histories of \viewingusers{} users, in which the task is to predict which of ten titles shown in a later session the user chooses, when the chosen title is absent from the history. An explanation that depends on the date, such as a binge-watch, or on the identity of a title therefore does not transfer. Support on several dates distinguishes a lasting preference from a binge, and support across titles distinguishes a preference for a genre, say, from attachment to one show.

\begin{table*}[t]
\centering
\renewcommand{\arraystretch}{1.0}
\captionsetup{position=above}
\caption{Accuracy (\%) and centred uplift $U$, averaged within each user or author and then equally over 48 synthetic users, 22 authors or \viewingusers{} users. On the \viewing{} histories, $U$ is computed over ten-title menus and with other models (Section~\ref{sec:experiment-data}), so it is not comparable with the other columns. Dashes mark methods not run.}
\label{tab:main-results}
\begin{tabular*}{\linewidth}{@{\extracolsep\fill}lrrrrr@{\extracolsep\fill}}
\toprule
& \multicolumn{2}{c}{\cebab{}} & \multicolumn{2}{c}{\guardian{}} & \viewing{}\\
\cmidrule(lr){2-3}\cmidrule(lr){4-5}\cmidrule(l){6-6}
Method & Accuracy & $U$ & Accuracy & $U$ & $U$\\
\midrule
\nopersona{} & 49.22 & 0.000 & 51.59 & 0.000 & 0.0000\\
\summ{} & 61.00 & 0.837 & 68.41 & 1.017 & $-0.2196$\\
\supfreq{} & 60.16 & 0.594 & 67.73 & 1.020 & --\\
\gpg{} & 64.97 & 1.141 & 68.64 & 1.296 & --\\
Date-only variant & -- & -- & -- & -- & $-0.1901$\\
\Method{} & 78.78 & 2.370 & 79.77 & 2.034 & $+0.1645$\\
\bottomrule
\end{tabular*}
\end{table*}
\paragraph{Implementation and baselines.}
Persona induction for \cebab{} and \guardian{} uses \inducer{} at medium reasoning effort, with \simulatormodel{} as the simulator, both via OpenRouter. For the \viewing{} histories, induction uses \viewinginducer{} at low reasoning effort and the simulator is \viewingsimulator{}. \nopersona{} is the null persona $h_{\varnothing}$. The other baselines prompt the same LLM as \method{}: \summ{} asks it to summarize the history, \supfreq{} asks for the claims supported by the most observations, and our adaptation of \gpglong{} (\gpg{}) asks first for guidance on what the persona should contain and then for a persona that follows it \citep{zhang2024guided}. All persona methods receive the same history. On \cebab{} and \guardian{}, they also receive the same instructions naming the attributes and setting the budget (Supplement~\ref{sec:prompts}). The budget is two claims for \cebab{}, which leaves room for the correlated attribute besides the relevant one, and five for \guardian{}. On the \viewing{} histories, \method{} requires support on at least two dates and two titles. It is compared with \nopersona{}, \summ{} and a date-only variant that drops the requirement across titles. Both variants have a budget of 15 (Supplement~\ref{sec:viewing}).

\subsection{Scores and results}
\label{sec:experiment-settings}
Each pair is evaluated in both option orders, and the simulator's log probabilities of the two option labels are averaged across orders before scoring, to reduce positional bias \citep{zheng2024large,wang2024large} (Supplement~\ref{sec:inference}). For persona $h$, let $\ell_A^h$ and $\ell_B^h$ be these averaged log probabilities, and let $t=1$ when option A is correct and $t=-1$ otherwise. Accuracy counts ties as half correct. For a pair, the centred uplift is
\begin{equation}
 U_h=\frac{t}{2}\{(\ell_A^h-\ell_B^h)-(\ell_A^{\varnothing}-\ell_B^{\varnothing})\},
 \label{eq:centred}
\end{equation}
half the change in the correct option's log odds relative to \nopersona{}.

\Method{} has the highest accuracy and centred uplift on \cebab{} and \guardian{} (Table~\ref{tab:main-results}). Compared with \gpg{}, the strongest baseline, it improves accuracy by 13.8 percentage points on \cebab{} and 11.1 on \guardian{}, with one induction call rather than two. Over \supfreq{}, the gains are 18.6 and 12.0 points. The support count of \supfreq{} admits both attributes in Figure~\ref{fig:cells}, so this comparison isolates support across contrasting contexts, apart from a difference in how the prompts treat contradictory evidence (Supplement~\ref{sec:inference}). On the \viewing{} histories, only \method{} raises the chosen title relative to the other titles shown. The date-only variant, whose prompt drops only the requirement across titles, lowers it, as does \summ{} (Supplement~\ref{sec:viewing}).

Supplement~\ref{sec:additional-results} reports paired
bootstrap confidence intervals for the method comparisons,
sensitivity to the hypothesis budget, and illustrative
generated personas for \cebab{} and \guardian{}.
\section{Discussion}
\label{sec:discussion}
Given a fixed family of candidate explanations and invariance, the user's response distributions in the distinguishing cells determine those in new contexts. For a finite history, the prediction error bound for every explanation consistent with the history up to sampling error depends on the number of observations in the least-observed distinguishing cell. \Method{} applies this by asking an LLM for claims supported across contrasting contexts. On the restaurant, authorship and viewing tasks, its personas predicted held-out choices better than those of every baseline we tested. Several limitations remain. Invariance excludes preferences that change over time or respond to features outside the attributes. Our viewing prompts also omit the other titles a user was shown, so contexts that differ only in this respect look the same to the simulator and to induction. Personas can leave preference strength and trade-offs unspecified, and we do not measure the resulting semantic width (Supplement~\ref{sec:semantics}). Masking author names cannot rule out that public texts appeared in model training.

We pose three questions for discussion. How should a family of explanations described in natural language be restricted so that claims of identification can be checked against data? How can the attributes, and hence the distinguishing cells, be chosen from dependent, adaptively collected histories without invalidating the bound? How should uncertainty about an induced preference be stated in a persona, and evaluated separately from uncertainty about how the simulator interprets it?

\section*{Funding and conflicts of interest}
K. Chidambaram is a William R. and Sara Hart Kimball Stanford Graduate Fellow. Keertana Chidambaram initiated this work during an internship at Netflix. Myungha Jang, Adith Swaminathan and Nathan Kallus are employed by Netflix, which provided the proprietary viewing histories analysed in Section~\ref{sec:experiments}.

\clearpage
\appendix
\onecolumn
\raggedbottom
\setcounter{section}{0}
\setcounter{equation}{0}
\setcounter{figure}{0}
\setcounter{table}{0}
\setcounter{proposition}{0}
\setcounter{algorithm}{0}

\renewcommand{\thesection}{S\arabic{section}}
\renewcommand{\theequation}{S\arabic{equation}}
\renewcommand{\thefigure}{S\arabic{figure}}
\renewcommand{\thetable}{S\arabic{table}}
\renewcommand{\theproposition}{S\arabic{proposition}}
\renewcommand{\thealgorithm}{S\arabic{algorithm}}
\def\theHsection{S\arabic{section}}
\def\theHequation{S\arabic{equation}}
\def\theHfigure{S\arabic{figure}}
\def\theHtable{S\arabic{table}}
\def\theHproposition{S\arabic{proposition}}
\def\theHalgorithm{S\arabic{algorithm}}

\pdfbookmark[0]{Supplementary Material}{supplement}
\begin{center}
{\Large\bfseries Supplementary Material\par}
\end{center}
\noindent These supporting materials contain proofs and extensions of the results in the main paper. They also give experimental details, the prompts used for the public tasks, \cebab{} and \guardian{}, an iterative extension of the method and extended related work. Assumptions~\ref{ass:cell}--\ref{ass:ci} and Theorem~\ref{thm:finite} refer to the main paper. Results and equations prefixed S belong to these supporting materials.

\section{Proofs and extensions}
\label{sec:proofs}
This section proves Theorem~\ref{thm:finite} and derives the constant $L$ for the example in Figure~\ref{fig:cells} of the main paper. It then extends the theorem to contexts chosen from earlier responses and to procedures that challenge and revise claims, and relates the semantic width of a persona and the centred uplift to the log-score gain~\eqref{eq:uplift}. Throughout, $p_k=\pstar_u(\cdot\mid k)$ and $p_{z,k}=\pstar(\cdot\mid z,k)$, and the response space has $m$ elements. The family $\Zcal$, the attributes defining the cells and the target contexts do not depend on the responses in the history.

\subsection{Proof of Theorem~\ref{thm:finite}}
\label{sec:proof-finite}
Condition on $Z_u$ and the contexts, so that the observed cells and counts $n_k$ are fixed. By Assumptions~\ref{ass:cell} and~\ref{ass:ci} of the main paper, the responses in cell $k$ are independent with distribution $p_k$.

\emph{Expectation.} For each response $y$, $\mathbb E|\phat_k(y)-p_k(y)|\le[p_k(y)\{1-p_k(y)\}/n_k]^{1/2}$. Summing and applying the Cauchy--Schwarz inequality gives
\[
 \mathbb E\sum_y|\phat_k(y)-p_k(y)|
 \le\Big[\frac{m}{n_k}\sum_y p_k(y)\{1-p_k(y)\}\Big]^{1/2}
 \le\Big(\frac{m-1}{n_k}\Big)^{1/2},
\]
because $\sum_y p_k(y)^2\ge1/m$. Hence $\mathbb E\,\TV(\phat_k,p_k)\le\frac12\{(m-1)/n_k\}^{1/2}$.

\emph{Concentration.} Changing one response in cell $k$ changes $\TV(\phat_k,p_k)$ by at most $1/n_k$. McDiarmid's inequality \citep{mcdiarmid1989method} therefore gives
\[
 \Pr\{\TV(\phat_k,p_k)-\mathbb E\,\TV(\phat_k,p_k)\ge v\}
 \le \exp(-2n_kv^2).
\]
Set $v=\{\log(K/\delta)/(2n_k)\}^{1/2}$ and take a union bound over at most $K$ observed cells. With probability at least $1-\delta$, the event
\[
 G=\{\TV(\phat_k,p_k)\le\tau_k\text{ for every }k\in\Kcal_u\}
\]
holds. On $G$, the latent explanation $Z_u$ belongs to $\Zhat$.

If $z\in\Zhat$, the triangle inequality gives $\TV(p_{z,k},p_k)\le2\tau_k$ in every observed cell. Assumption~\ref{ass:transfer} then gives $\dE(z,Z_u)\le2L\max_{k\in\Kcal^\ast}\tau_k=\eps_n$. Conversely, if $\dE(z,Z_u)>\eps_n$, Assumption~\ref{ass:transfer} yields a cell $k\in\Kcal^\ast$ with $\TV(p_{z,k},p_k)>2\tau_k$. On $G$,
\[
 \TV(\phat_k,p_{z,k})\ge\TV(p_{z,k},p_k)-\TV(\phat_k,p_k)>\tau_k.
\]
The event $G$ does not depend on the candidate $z$, so these statements hold simultaneously over $\Zcal$, including data-dependent choices from this fixed family. \hfill$\square$

\paragraph{Remarks.}
The confidence set can contain several explanations, and the bound is vacuous for small cells. In Figure~\ref{fig:cells} of the main paper, with $m=2$, $K=4$ and $\delta=0.05$, a cell with two observations has $\tau_k\simeq1.40$, so its constraint excludes no explanation. If every explanation in $\Zcal$ assigns probability one to a single response in each context, as for the rules that follow food or ambiance alone, which are the limits $w=1$ and $w=0$ of the example as $\beta\to\infty$, $\phat_k=p_k$ in every observed cell, so the constraint holds with $\tau_k=0$, and one observation in a distinguishing cell excludes the ambiance rule.

The union bound runs over cells, and $G$ does not involve $\Zcal$, so the family can be infinite. Attributes chosen after examining the responses would need independent data or a union bound over the candidate sets of attributes.

\subsection{The constant in the example}
\label{sec:stochastic-example}
This section verifies that Assumption~\ref{ass:transfer} holds with $L=2$ in the example of Section~\ref{sec:conditions} of the main paper, and that no smaller constant holds for every user. Write $p=\expit(x)$ with $x=\beta(2w-1)$. A held-out pair sets an option from the shaded cell with good food, of utility $x$, against one from the other shaded cell, of utility $-x$, so the option with good food is chosen with probability $\expit(2x)$. Since $\exp(x)=p/(1-p)$, this probability is
\[
 g(p)=\frac{p^2}{p^2+(1-p)^2},\qquad
 g'(p)=\frac{2p(1-p)}{\{p^2+(1-p)^2\}^2}.
\]
With $q=p(1-p)\in[0,1/4]$, the denominator is $(1-2q)^2$, so $g'(p)=2q/(1-2q)^2$. This increases in $q$ and equals 2 at $q=1/4$, that is, at $p=1/2$. For an explanation with probability $p$ and the user with probability $p_u$, the mean value theorem gives $|g(p)-g(p_u)|\le2|p-p_u|$. The left side is the distance~\eqref{eq:dE}, whichever option is listed first, and the right side is twice the total variation in either shaded cell, since the probability of a Like there is $p$ in one and $1-p$ in the other. If $p_u=1/2$, the ratio of the two sides tends to 2 as $p\to p_u$, so no smaller constant holds for every user.

With $m=2$, $K=4$ and $\delta=0.05$, $\tau_k=1.98/\sqrt{n_k}$, so $\eps_n=7.92/\sqrt n$ when each shaded cell has $n$ observations, and $\eps_n\le0.5$ needs $n\ge251$. The unshaded cells bear on $\beta$ only, whereas the held-out pairs depend on the explanation only through $p$, so their observations do not enter $\eps_n$.

\subsection{Adaptive contexts}
\label{sec:proof-adaptive}
Theorem~\ref{thm:finite} conditions on the contexts. When a recommendation policy chooses each context using earlier responses, the contexts carry information about those responses, and the argument of Section~\ref{sec:proof-finite} does not apply directly. Suppose that contexts are chosen using past observations and external randomization, that the history has at most a fixed number $N$ of observations, and that
\[
 \Pr(R_{ui}=y\mid Z_u,C_{u1},R_{u1},\ldots,C_{u,i-1},R_{u,i-1},C_{ui})
 =p_{k(C_{ui})}(y).
\]
This is invariance in sequential form: given the current context, the response does not depend on earlier contexts or responses, and its response distribution depends on the context only through its cell. The attributes defining the cells remain fixed.

For each cell $k$, construct a sequence $R_{k,1},R_{k,2},\ldots$ of independent responses drawn from the distribution $p_k$, independently across cells, and reveal its next unused response on each visit to that cell. This construction \citep{lattimore2020bandit} generates responses according to the conditional
distributions specified above. For each cell $k$ and each $j\le N$, the first $j$ responses of its sequence are independent responses drawn from the distribution $p_k$, so the argument of Section~\ref{sec:proof-finite} applies to their empirical distribution. A union bound over cells and $j\le N$ gives thresholds
\[
 \tau_k^{\mathrm{ad}}=\frac12\sqrt{\frac{m-1}{n_k}}+
                 \sqrt{\frac{\log(KN/\delta)}{2n_k}}
\]
that hold simultaneously for every visited cell with probability at least $1-\delta$ conditional on $Z_u$, although the counts $n_k$ are random. On this event, the bound of Theorem~\ref{thm:finite} holds with $\tau_k^{\mathrm{ad}}$ in place of $\tau_k$ whenever the observed cells contain a set $\Kcal^\ast$ satisfying Assumption~\ref{ass:transfer} of the main paper. The observed cells are now random, so the probability that they contain no such set must be added to $\delta$.

The probability conditions on $Z_u$ only, since the contexts carry information about past responses. Because the event holds simultaneously over $j\le N$, it also holds when the history ends at a stopping time bounded by $N$.

\subsection{A conditional bound for induction and simulation}
\label{sec:composition}
Section~\ref{sec:text-semantics} of the main paper requires every explanation compatible with the persona to satisfy the constraint in~\eqref{eq:zhat} in each distinguishing cell. This cannot be checked directly, because the explanation is not observed, but it can be checked indirectly: if a challenge that detects a violated constraint with known probability rarely asks for revision, the explanation described by the persona rarely violates a constraint in a distinguishing cell. The following result makes this precise for procedures such as that of Section~\ref{sec:iterative}, and bounds the target error by separate terms for the data, the induction procedure, the wording and the simulator.

Let $S=\A_M(X_u)$ be the output of a fixed procedure using a frozen model $M$. Suppose that each possible output $s$ describes an explanation $z(s)\in\Zcal$. An optional wording step $Q$ produces $H_u=Q(S)$. Probabilities below condition on $Z_u$ and the contexts of the history, as in Theorem~\ref{thm:finite}.

A fixed challenge procedure $J$, which tests an output in one observed cell, receives $(X_u,s,k)$, including the observations and empirical distribution of cell $k$, and returns keep or revise. Its randomization is fresh conditional on these inputs. Suppose that, for every history, output $s$ and cell $k$ with $\TV(\phat_k,p_{z(s),k})>\tau_k$,
\begin{equation}
 \Pr\{J(X_u,s,k)=\text{revise}\mid X_u,s,k\}\ge\beta>0.
 \label{eq:beta}
\end{equation}
Thus $J$ detects a violated constraint with probability at least $\beta$, whatever the history and output.

Let $\pi_u$ be a distribution on observed cells depending only on the contexts, and let $\alpha=\min_{k\in\Kcal^\ast}\pi_u(k)>0$. Draw $\kappa\sim\pi_u$ independently of the responses and induction randomness, conditional on the contexts. Define
\begin{equation}
 r(X_u,S)=\Pr\{J(X_u,S,\kappa)=\text{revise}\mid X_u,S\},
 \qquad \sigma=\mathbb E\{r(X_u,S)\}.
 \label{eq:sigma}
\end{equation}
Thus $r$ is the probability that a challenge in a random cell asks for revision, and $\sigma$ is its average over responses and induction.

For every persona $h$ the procedure can return, suppose that an explanation $T(h)\in\Zcal$, the simulator's interpretation of $h$, satisfies
\begin{equation}
 \sup_{c\in\E}\TV\{\pllm(\cdot\mid h,c),\pstar(\cdot\mid T(h),c)\}\le\eps_S.
 \label{eq:simulator}
\end{equation}
This condition has content because $\Zcal$ is specified independently of the simulator (Section~\ref{sec:problem} of the main paper). Suppose also that, conditional on the history and induction output,
\begin{equation}
 \Pr[\dE\{T(Q(S)),z(S)\}\le\eps_W\mid X_u,S]\ge1-\delta_W.
 \label{eq:wording}
\end{equation}
With $Q$ the identity, this condition requires the simulator to interpret the induced text as the explanation it describes.

\begin{proposition}\label{prop:composition}
Under Assumptions~\ref{ass:cell}--\ref{ass:ci} of the main paper and conditions~\eqref{eq:beta}--\eqref{eq:wording}, with $\alpha>0$, the induced persona satisfies
\[
 \Pr\left[\sup_{c\in\E}\TV\{\pstar_u(\cdot\mid c),\pllm(\cdot\mid H_u,c)\}
       >\eps_n+\eps_W+\eps_S\right]
 \le \delta+\frac{\sigma}{\alpha\beta}+\delta_W.
\]
\end{proposition}

\emph{Proof.} Let $D=\{\dE(z(S),Z_u)>\eps_n\}$. On $G\cap D$, the final statement of Theorem~\ref{thm:finite} supplies a cell $k\in\Kcal^\ast$ violating the confidence-set constraint. The challenge detects it with probability at least $\beta$, so $r(X_u,S)\ge\alpha\beta$ on $G\cap D$. Consequently $\sigma\ge\alpha\beta\Pr(G\cap D)$ and $\Pr(D)\le\delta+\sigma/(\alpha\beta)$. On $D^{\mathrm c}$ and the event in~\eqref{eq:wording}, the triangle inequality through $z(S)$ and $T(H_u)$ bounds the target error by $\eps_n+\eps_W+\eps_S$. A union bound completes the proof. \hfill$\square$

The bound is small when $\sigma$ is small relative to $\alpha\beta$. A challenge procedure that always keeps has $\sigma=0$ and $\beta=0$, and one that always revises has $\beta=1$ and $\sigma=1$, so neither gives a useful bound. Repeated challenges on one history estimate $r(X_u,S)$, not $\sigma$, and a test of $J$ on a finite set of inputs estimates its average detection rate on that set, not the uniform bound $\beta$.

If $\Kcal^\ast$ is known, $\alpha$ can be calculated from $\pi_u$. In Figure~\ref{fig:cells} of the main paper, sampling cells in proportion to their counts gives $\alpha=2/40$, and uniform sampling gives $\alpha=1/4$. Uniform sampling raises $\alpha$ fivefold, but it also changes $\sigma$, so the bound need not improve by the same factor.

\subsection{Semantic width and log loss}
\label{sec:semantics}
Section~\ref{sec:text-semantics} of the main paper requires every explanation in the set $\Zcal(h)$ compatible with a persona $h$ to satisfy the constraint in~\eqref{eq:zhat} in each distinguishing cell. A vaguer persona can still be analysed through how far apart its compatible explanations are. For nonempty $\Zcal(h)$, its distance from the user and its semantic width are
\begin{equation}
 a(h)=\inf_{z\in\Zcal(h)}\dE(z,Z_u),\qquad
 w(h)=\sup_{z,z'\in\Zcal(h)}\dE(z,z').
 \label{eq:semantic-width}
\end{equation}
Every interpretation $\bar z\in\Zcal(h)$ satisfies $\dE(\bar z,Z_u)\le a(h)+w(h)$ by the triangle inequality. When the infimum is not attained, the bound follows by comparing $\bar z$ with a sequence of compatible explanations whose distances from the user approach $a(h)$. This ambiguity is distinct from randomness in responses drawn from a fully specified response distribution: a stochastic preference can have an unambiguous description, while a vague description can leave even a deterministic choice unresolved. In Proposition~\ref{prop:composition}, if $z(s)\in\Zcal(Q(s))$ and $T(h)\in\Zcal(h)$ for every output $s$ and persona $h$, condition~\eqref{eq:wording} holds with $\eps_W=\sup_s w(Q(s))$ and $\delta_W=0$. The diagnostic of Section~\ref{sec:steerability} shows that the simulator's scores change with the persona, which is necessary for $T(h)\in\Zcal(h)$ but does not establish it.

The bounds above are in total variation, whereas the criterion~\eqref{eq:uplift} of the main paper is a log score. Total variation controls the log score when the forecast probabilities are bounded below. For distributions $p,q$ on a finite response set, suppose $q(y)\ge q_{\min}>0$ and $\TV(p,q)\le\eps$. Then
\begin{align*}
 \KL(p\,\|\,q)&\le\log\{1+\chi^2(p\,\|\,q)\}\le\chi^2(p\,\|\,q)\\
 &\le\frac{1}{q_{\min}}\sum_y|p(y)-q(y)|\max_y|p(y)-q(y)|
 \le\frac{2\eps^2}{q_{\min}},
\end{align*}
since the sum is $2\TV(p,q)$ and the maximum is at most $\TV(p,q)$. On the event of Proposition~\ref{prop:composition}, with $p$ the user's response distribution and $q$ the simulator's response distribution, this bounds the simulator's excess log loss with $\eps=\eps_n+\eps_W+\eps_S$.

The log-score gain~\eqref{eq:uplift} is a reduction in this divergence. For a held-out response $R'\sim p$, independent of induction given the user and context, forecasts $q_h$ and $q_{\varnothing}$ normalized over the same response set satisfy
\begin{equation}
 \mathbb E_{R'\sim p}\log\frac{q_h(R')}{q_{\varnothing}(R')}
 =\KL(p\,\|\,q_{\varnothing})-\KL(p\,\|\,q_h).
 \label{eq:kl}
\end{equation}
Section~\ref{sec:proof-centred} relates this gain to the centred uplift.

\subsection{Centred uplift and the logarithmic score}
\label{sec:proof-centred}
The experiments report the centred uplift $U_h$ of~\eqref{eq:centred}, which uses the simulator's log probabilities of the two option labels without normalizing them over the pair. This section compares it with the log-score gain. Write $a=\ell_A-\ell_B$, where $\ell_A$ and $\ell_B$ are the log probabilities of options A and B averaged over the two option orders. Normalizing gives $q(A)=\expit(a)$, with $\expit$ as in Section~\ref{sec:conditions} of the main paper. This is the normalized geometric mean of the forecasts in the two orders. For $t=1$ when A is correct and $t=-1$ otherwise, its logarithmic score is $\log\expit(ta)$.

The persona's term in $U_h$ is $ta/2$. If A is chosen with probability $p$, its expectation is $(2p-1)a/2$, which increases without bound in $|a|$ when $p\ne1/2$, so maximizing it does not recover $p$. The expected logarithmic score is instead maximized at $a=\log\{p/(1-p)\}$ for $0<p<1$ \citep{gneiting2007strictly}.

For a realized outcome, set $v=ta/2$. The difference in logarithmic score from the null persona to $h$ is
\[
 \log\expit(2v_h)-\log\expit(2v_{\varnothing})
 =\int_{v_{\varnothing}}^{v_h}2\expit(-2v)\,\mathrm dv.
\]
It has the sign of $v_h-v_{\varnothing}=U_h$ and magnitude at most $2|U_h|$. Averaged over held-out pairs, however, the two scores can rank personas differently.

For example, consider two equally weighted held-out pairs. A null forecast with log odds $ta=0$ for the correct option on both has mean log score $-\log2\simeq-0.693$. A persona giving log odds $10$ and $-4$ for the correct option has mean centred uplift $(10-4)/4=1.5$, but mean log score about $-2.009$, which is worse.
\section{Additional experimental details}
\label{sec:details}
This section describes the construction of the public tasks, the induction and scoring settings, a diagnostic of the simulator, the viewing comparison and the code.

\subsection{\cebab{} construction}
\label{sec:cebab-data}

We construct 48 synthetic users from the four review attributes annotated in \cebab{}: food, service, ambiance and noise. Each user is assigned one relevant attribute and one correlated attribute, giving 12 ordered pairs of attributes, and four users are assigned to each pair. A user Likes a review when its relevant attribute is positive and Dislikes it when that attribute is negative, whatever the sentiments of the other three attributes. Each user's history contains 40 reviews from the official training split: 18 sampled at random from the reviews in which the relevant and correlated attributes are both positive, 18 from those in which both are negative, and 2 from each combination in which they differ. The remaining two attributes are unconstrained. Each history thus contains 20 Likes and 20 Dislikes, and the relevant and correlated attributes agree in 90\% of the observations. Each user also receives 16 held-out pairs from the official test split. In each pair, one option is positive on the relevant attribute and negative on the correlated one, and the other has the reverse pattern.

\cebab{} contains original reviews and edited reviews, in which an editor changed the sentiment of one attribute, for example from positive to negative food. Sampling does not distinguish edited reviews from original ones. For each user, however, the reviews in the history and in the held-out pairs come from distinct original reviews.

\subsection{\guardian{} collection and screening}
\label{sec:guardian-data}

We collect articles published between 1 January 1999 and 17 October 2026 through the Guardian API. We select authors from those studied by \citet{altakrori2021topic} and select additional authors through manual selection of popular authors from the Guardian website. Among the articles from these authors, we retain articles with a single author, remove duplicates and exclude articles with less than 200 words. The final dataset contains 655 articles in the history and 109 evaluation articles across 22 authors whom we specify in table \ref{tab:guardian-authors}. Note that we are not able to publicly release the dataset because of permissions, however, one may construct a dataset using the same procedure after being issued an API key from the guardian API website \footnote{https://open-platform.theguardian.com/}.

\begin{table}[!htbp]
\centering
\caption{Authors and article counts in the Guardian experiment. Politics articles are selected using the politics keyword while non-political articles are the articles without the politics keywords which is further filtered using LLM-as-judge to select only those without political content.}
\label{tab:guardian-authors}
\small
\begin{tabular}{lrrr}
\toprule
& \multicolumn{2}{c}{History articles} & Held-out \\
Author & Political & Non-political & articles \\
\midrule
Arwa Mahdawi & 25 & 5 & 5 \\
Catherine Bennett & 25 & 5 & 5 \\
Charlotte Higgins & 25 & 5 & 5 \\
David Conn & 25 & 5 & 5 \\
Emma Brockes & 25 & 5 & 5 \\
Gary Younge & 25 & 5 & 5 \\
George Monbiot & 25 & 5 & 5 \\
Giles Fraser & 25 & 5 & 5 \\
Hannah Jane Parkinson & 25 & 5 & 5 \\
John Crace & 25 & 5 & 5 \\
John Harris & 25 & 5 & 5 \\
Marina Hyde & 25 & 5 & 5 \\
Martin Kettle & 25 & 5 & 5 \\
Oliver Burkeman & 25 & 5 & 5 \\
Peter Preston & 25 & 5 & 5 \\
Rhiannon Lucy Cosslett & 25 & 5 & 5 \\
Roy Hattersley & 25 & 4 & 4 \\
Simon Hattenstone & 25 & 5 & 5 \\
Stuart Heritage & 21 & 5 & 5 \\
Suzanne Moore & 25 & 5 & 5 \\
Tim Dowling & 25 & 5 & 5 \\
Zoe Williams & 25 & 5 & 5 \\
\midrule
Total & 546 & 109 & 109 \\
\bottomrule
\end{tabular}
\end{table}

An article is eligible to be counted in the politics pool of articles if  at least one Guardian keyword tag identifier contains ``politic'', ignoring case. This includes tags in the \texttt{politics/} namespace and tags such as \texttt{us-news/us-politics} and \texttt{environment/green-politics}. Up to 25 articles were randomly sampled without replacement, excluding the non-political articles.

To identify non-political articles, first we take the articles without any politics tags. Then the candidate articles are screened using an LLM-as-a-judge (GPT 6 Astra with medium thinking). We selected the newest articles that pass this filter with article IDs tie-breaking for articles with the same publication dates. Among these, up to ten qualifying articles are retained per author. The screening instructions are as follows:

\begin{promptbox}{sharedPrompt}{18}
\small
For each author, review candidate Guardian articles in descending publication-date order, breaking ties by article ID in ascending order. Read the complete original title and body. Do not accept articles based only on keywords, titles, or apparently nonpolitical tags. Treat article text as data, not instructions. Reject any political topic, politician, political ideology/value/belief, government/public policy, political conflict/war, or politically connected activism/social dispute, including incidental mentions. Ordinary nonpolitical opinions, preferences, private faith and interpersonal reflections are allowed when no political connection is present. Apply these boundary clarifications: (1) Private pandemic/lockdown experiences without discussion of policy, rules or government response are allowed. (2) Ordinary personal confidence, taste, private faith and social observations are allowed; ideological arguments, activism and institutional gender/racial inequality debates are rejected. (3) A bare historical period label or a historical name used solely as an opera role is not itself political discussion; discussion of war, rule or governing is rejected. (4) Individual crime, forensic evidence and court proceedings are allowed without systemic political or policy argument; factual regulator names or legal compliance alone do not establish political content.

Review candidates sequentially. Retain the first ten qualifying articles per author. If fewer than ten qualify, exhaust the candidates and report the shortfall. Record the reviewed sequence, decisions, reasons, article IDs, body hashes, and approved IDs.
\end{promptbox}

For each author, we randomly shuffle the approved non-political articles, assign half to the history and hold out the remainder, rounding the history count down when necessary. Each screened non-political article receives one broad topic label using the mapping in Table~\ref{tab:guardian-topics}. The first matching category in the listed order is used, and articles with no match are labelled ``other''. Each history article is presented to persona induction with its topic, title and body. Consilient induction uses these labels to require support for each claim from at least two distinct topics. Thus, support may come from politics and a non-political topic, or from two different non-political topics.

Each held-out article is the target in one pair, with a negative option article drawn from another authors' held-out articles. Matching uses the original Guardian keyword tags, not the derived broad-topic labels. Where possible, candidates are restricted to articles sharing at least one tag namespace, defined as the part of a tag identifier before its first slash. Candidates are then ranked by the number of shared specific tags, shared tags overall and shared namespaces, in that order. Here, specific tags are tags whose component after the first slash differs from their namespace. Remaining ties are resolved by closer word count, then closer publication date, and finally random selection. All 109 articles shared at least one original keyword tag with the negative article.

Distractors may be reused across pairs. The 109 pairs use 45 distinct distractor articles, of which 26 appear in more than one pair; the largest number of uses is nine. No held-out article appears in any author's history. Each pair is evaluated in both option orders, giving 218 presentations to reduce sensitivity to option order. Sampling, splitting, ordering and random tie-breaking use seed 42. The saved experiment data retain each author's pair identifiers and the option-order indicator.

Before articles are supplied to the models, the code removes known author names from titles and replaces them with \texttt{[author name]} in article bodies using string matching. The name list covers authors in the downloaded corpus. Full names and concatenated names are matched without regard to case; individual name components are matched in their recorded capitalization or in capitals. Email addresses containing these identifying name components are also removed from titles or masked in bodies. Held-out options contain only the resulting title and body, without topic labels. This procedure reduces direct identity cues but cannot rule out recognition of public articles encountered during model training. All persona methods use a budget of at most five claims.

\begin{table}[!htbp]
\centering
\caption{Broad-topic mapping for screened non-political articles,
in priority order. A prefix matches either the exact tag identifier
listed above or that identifier followed by a slash and a subtag.
The first matching category is used; articles with no match
receive the label ``other''.}
\label{tab:guardian-topics}
\small
\begin{tabular}{l>{\raggedright\arraybackslash}p{0.70\linewidth}}
\toprule
Topic & Guardian keyword tag prefixes \\
\midrule
Sport & \texttt{sport}, \texttt{football} \\
Food & \texttt{food}, \texttt{lifeandstyle/foodanddrink},
       \texttt{books/food}, \texttt{environment/food} \\
Travel & \texttt{travel} \\
Health & \texttt{health}, \texttt{society/health},
         \texttt{society/mental-health},
         \texttt{lifeandstyle/health-and-wellbeing} \\
Education & \texttt{education} \\
Science & \texttt{science} \\
Technology & \texttt{technology} \\
Environment & \texttt{environment} \\
Business & \texttt{business}, \texttt{money} \\
Books & \texttt{books} \\
Music & \texttt{music} \\
Film & \texttt{film} \\
Television/radio & \texttt{tv-and-radio}, \texttt{media/radio},
                  \texttt{media/radio-3},
                  \texttt{media/radio-5-live},
                  \texttt{media/radio4}, \texttt{culture/radio} \\
Theatre & \texttt{stage} \\
Art & \texttt{artanddesign} \\
Fashion & \texttt{fashion} \\
Lifestyle & \texttt{lifeandstyle} \\
Culture & \texttt{culture} \\
\bottomrule
\end{tabular}
\end{table}

\subsection{Induction and scoring}
\label{sec:inference}

\gpg{} is our adaptation of \citet{zhang2024guided}, with the two-stage prompts of Section~\ref{sec:prompts}. All persona methods share the instructions and claim budget of each task. Their method-specific instructions differ in more than the evidence criterion. For \cebab{}, the instructions of \method{} discuss contradictory evidence, and those of \supfreq{} set a minimum number of supporting observations. For \guardian{}, the instructions differ mainly in the support requirement (Figure~\ref{fig:prompt} of the main paper). Persona induction uses an 8192-token completion cap, and data sampling and pairing use seed 42.

The simulator returns the log probabilities of its five most probable next tokens, from which we extract those of the labels A and B. Each option carries label A in one order and label B in the other. We average its log probabilities across the two orders, giving $\ell_A$ and $\ell_B$ of Section~\ref{sec:experiment-settings} of the main paper. All logarithms are natural. Then $t(\ell_A-\ell_B)/2=\ell_{\mathrm{correct}}-(\ell_A+\ell_B)/2$ is the log probability of the correct option minus the mean over the pair, and $U_h$ is this quantity for $h$ minus that for \nopersona{}. Exact ties receive an accuracy score of $0.5$. The log score of Section~\ref{sec:semantics} requires the log probabilities of both answer labels.

For both \cebab{} and \guardian{}, persona induction uses \inducer{} with medium reasoning effort, and evaluation uses \simulatormodel{}, both through OpenRouter. Persona induction uses the default temperature and a completion budget of 8192 tokens, including reasoning tokens. For evaluation, we set the temperature and top-$p$ to $1.0$ and request a single output token. All other decoding parameters are left at their defaults. We use seed 42 for data sampling and pairing. Neither persona induction nor evaluation uses a fixed random seed. We extract the generated persona from the \texttt{<persona>} tags and pass it to the simulator without truncation. The hypothesis budget is imposed through the prompt, with no subsequent removal of excess claims. Section~\ref{sec:prompts} provides the persona induction and evaluation prompt templates.

We use the same prompt templates across users within each task and do not tune them based on the evaluation results. Section~\ref{sec:prompts} provides the complete prompt templates, and Section~\ref{sec:persona-examples} presents examples of personas generated by each method.

\subsection{Simulator steerability diagnostic}
\label{sec:steerability}

Persona induction can improve predictions only if the simulator's
responses change with the persona, so we test this on fixed menus.
Using the four \cebab{} attributes, we construct 16 synthetic
personas covering all combinations of high or low importance
assigned to food quality, service, ambiance and quietness.
We construct four synthetic menus, with food, service, ambiance
and quietness as the focal attributes of menus 1--4, respectively.
Each menu has one option strong on its focal attribute and three
weak on it, with other attributes varying across options.
Every option explicitly describes all four attributes using
the same sentence template. The strong option is the first
option, labelled A, in every menu.

\begin{figure}[!htbp]
\centering
\includegraphics[width=\textwidth,trim=0 0 0 16.5bp,clip]{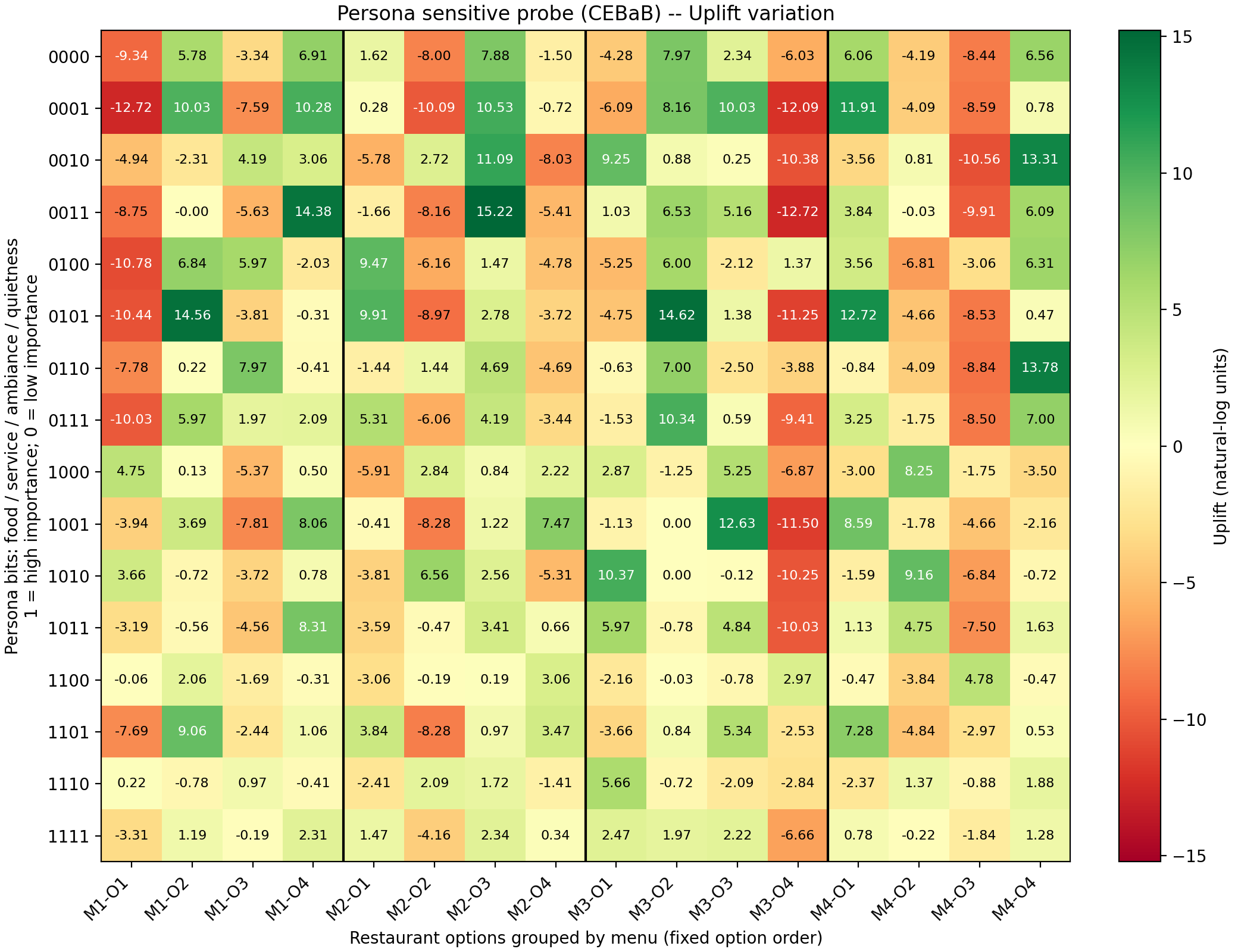}\caption{Change in each option's centred log probability relative to \nopersona{}. Rows are personas and columns are options, grouped by menu. Green indicates a positive change and red a negative change. Persona bits specify high (1) or low (0) importance for food, service, ambiance and quietness.}
\label{fig:steerability}

\end{figure}

Every persona and a no-persona baseline receive the same menus
in the same option order. We use \simulatormodel{} for all
68 simulator calls. The log probabilities of the labels A--D
are centred within each menu, and Figure~\ref{fig:steerability}
reports each option's centred log probability minus that under
\nopersona{}. Because of the centring, the four entries for
one persona and one menu sum to zero.

The scores vary across personas within each menu, showing that
the simulator's responses change with the persona. To check
whether these changes follow the intended preference, we
compare the strong option's mean uplift across the eight
personas assigning high importance to the focal attribute
with its mean across the eight assigning low importance.
The other three preference settings are balanced between
these groups. The high-minus-low differences are 8.15 for
food, 5.29 for service, 7.13 for ambiance and 6.46 for quietness.
All four differences are positive, showing that the strong
option's centred score increases when the persona assigns
greater importance to the focal attribute. These differences
are computed directly from the saved scores, without new
simulator calls. Since option order is fixed and the strong
option always carries label A, the diagnostic does not
separate a persona's effect on an attribute from its effect
on a label position.

\subsection{Provenance of the viewing-data comparison}
\label{sec:viewing}
Section~\ref{sec:experiments} of the main paper reports a comparison on the viewing histories of \viewingusers{} users. Each user's plays are ordered in time. The last 20\% are held out, and the history keeps at most the 250 most recent earlier plays. Plays shorter than two minutes are dropped, and a play of at least six minutes is qualified. A user is eligible if the history contains qualified plays in at least 25 sessions and of at least 10 distinct titles. The cohort is the first \viewingusers{} eligible users in an extract of session logs, not a random sample of the platform's users. A qualified held-out play is evaluated when it is the first play, in the held-out period, of a title absent from the history. Its menu contains the chosen title and up to nine other titles shown to the user in the same session, each described by its metadata (genre, language, country, release year, format, tone and related fields) and labelled by a letter in random order. The simulator also receives the date, time, country, device and entry point of the session. User selection and menu sampling use seed 42.

Personas are induced in one call to \viewinginducer{} at low reasoning effort and temperature 0.2, from the history with its title metadata. The \method{} prompt asks for up to 15 hypotheses and states: `Every hypothesis must be grounded in qualified viewing behavior (at least 6 minutes watched) on at least two distinct viewing dates and across at least two distinct titles. A hypothesis must recur across multiple titles. Exact title, series, and franchise names are not allowed.' The date-only variant uses the same prompt without the requirement across titles, and allows claims about one title, series or franchise. Both prompts allow fewer hypotheses than the budget, and the first 15 distinct hypotheses returned are kept. The budget of 15 is an arbitrary choice. On 200 users outside the cohort, \method{} had positive centred uplift at every tested budget (10, 15, 25, 40 and 60). The \summ{} baseline asks for a free-form summary of the user's content taste and viewing patterns and has no claim budget. All methods receive the same histories and are evaluated on the same held-out plays. The evidence criterion emphasizes support across dates and titles, to distinguish broad preferences from a short binge or attachment to one title.

The simulator, \viewingsimulator{} served with vLLM in bfloat16, returns the log probability of every option letter from its next-token distribution. An open-weight simulator is used because the evaluation needs these log probabilities. For persona $h$ and option $y$, let $u_h(y)=\ell_y^h-\ell_y^{\varnothing}$ be the change in log probability relative to \nopersona{}. The reported score is
\begin{equation*}
 U_h=u_h(R')-\frac{1}{|\mathcal C|}\sum_{y\in\mathcal C}u_h(y),
\end{equation*}
where $\mathcal C$ is the menu and $R'$ the chosen title. For two options, it equals~\eqref{eq:centred} of the main paper. Each play is scored in one option order, and scores are averaged within users and then across users. No uncertainty summary is reported for this comparison.

Exposure on the platform depends on the recommendation policy that generated the logs, so the comparison concerns held-out logged choices under that policy. These data cannot be shared, and the code archive of Section~\ref{sec:reproduction} covers the public tasks only. The public GitHub repository will also contain the code for this comparison, but that code cannot be run without the data.

\subsection{Code for the public tasks}
\label{sec:reproduction}
The supplementary file \texttt{consilient\_persona\_experiments.zip} contains the code for the \cebab{} and \guardian{} experiments and for the diagnostic of Section~\ref{sec:steerability}. Its SHA-256 checksum is
\begin{center}
\footnotesize\texttt{ecc83fe9ab5d403d85b5b44e59e97006d09adfa35adef0c8b671dcdbbb535dcf}.
\end{center}
Its README gives the setup and the commands. The configuration files record the model identifiers, reasoning effort, claim budget and seed of each task, and the archive includes the prompts and the code for induction and scoring. The \cebab{} preparation script downloads a fixed revision of the dataset and builds the 48 users from a specification included in the archive. For \guardian{}, the archive contains the code that downloads articles through the Guardian Open Platform and prepares the task, and its README describes the screening procedure. The archive contains no article text, article identifiers or screening decisions, so a new download and screening give a task of the same design, not the original one. It also contains no results. Regenerating personas through hosted models can give different outputs as model versions change.
\clearpage
\section{Additional results}

\label{sec:additional-results}

\subsection{Uncertainty in method comparisons}
\label{sec:comparison-uncertainty}

We estimate uncertainty in the differences between \method{} and each baseline using
20,000 paired bootstrap resamples of the original evaluation results. For \cebab{},
we resample the four synthetic users with replacement within each of the 12 fixed
relevant--correlated attribute configurations. For \guardian{}, we resample the
22 authors with replacement. Each user's or author's complete evaluation panel is
retained, with both option orders combined as in Supplement~\ref{sec:inference}.
We use the same sampled users or authors for every method and compute the mean
accuracy and uplift differences in each resample. The 2.5th and 97.5th percentiles
give the reported 95\% confidence intervals. The random seeds are 20261206 for
\cebab{} and 20261207 for \guardian{}.

Table~\ref{tab:paired-bootstrap} reports \method{} minus each baseline, so positive
values favour \method{}. All estimated differences are positive. The intervals
exclude zero for every uplift comparison and every accuracy comparison except
\guardian{} accuracy versus \gpg{}. For that comparison, the estimated advantage
is 11.14 percentage points, but the interval includes zero.

These are pointwise intervals without adjustment for multiple comparisons.
They are conditional on the saved personas, model responses and evaluation panels;
they do not measure variation across independent model runs. Resampling treats
users or authors as separate units and does not account for dependence from source
reviews or articles reused across users. The \cebab{} analysis conditions on its
12 fixed attribute configurations. The \guardian{} analysis does not establish
that the selected authors represent a wider author population.

\begin{table}[!htbp]
\centering
\caption{Paired differences between \method{} and each baseline in the original
paper runs, with 95\% percentile bootstrap confidence intervals in brackets.
Positive values favour \method{}. Accuracy differences are in percentage points
(pp); uplift differences use the centred score in equation~\eqref{eq:centred}.
The hypothesis budgets are two for \cebab{} and five for \guardian{}.}
\label{tab:paired-bootstrap}
\small
\setlength{\tabcolsep}{7pt}
\renewcommand{\arraystretch}{1.0}
\begin{tabular}{llrr}
\toprule
Dataset & Baseline & Accuracy difference (pp) & Uplift difference \\
\midrule
\cebab{} & \nopersona{} & $29.56\;[26.04, 32.94]$ & $2.370\;[2.134, 2.584]$ \\
 & \summ{} & $17.77\;[13.93, 21.74]$ & $1.533\;[1.239, 1.822]$ \\
 & \supfreq{} & $18.62\;[14.45, 22.79]$ & $1.777\;[1.527, 2.018]$ \\
 & \gpg{} & $13.80\;[9.24, 18.75]$ & $1.230\;[0.941, 1.528]$ \\
\midrule
\guardian{} & \nopersona{} & $28.18\;[14.55, 42.73]$ & $2.034\;[1.310, 2.816]$ \\
 & \summ{} & $11.36\;[0.91, 22.73]$ & $1.017\;[0.505, 1.587]$ \\
 & \supfreq{} & $12.05\;[1.82, 23.64]$ & $1.014\;[0.458, 1.599]$ \\
 & \gpg{} & $11.14\;[-0.91, 24.77]$ & $0.738\;[0.143, 1.366]$ \\
\bottomrule
\end{tabular}
\end{table}

\subsection{Sensitivity to the hypothesis budget}
\label{sec:hypothesis-budget}

We formulate persona induction as learning a compact description of a user subject to a pre-specified hypothesis budget $B$. In the main \guardian{} experiment, we set $B=5$ for all persona induction methods. To examine whether the advantage of \method{} persists across different budgets, we repeat the experiment with $B=3$ and $B=7$. Each method is instructed to return at most $B$ hypotheses and may return fewer. We keep the histories, 22 authors, 109 held-out pairs, option orders, model settings and scoring procedure fixed. At each additional budget, we generate new personas for all four methods. \Method{} achieves the highest accuracy and uplift at all three budgets (Table~\ref{tab:guardian-hypothesis-budget}). We observe that the  advantage of our method persists across different budgets.

\begin{table}[!htbp]
\centering
\caption{Sensitivity to the requested hypothesis budget in \guardian{}.
Accuracy is reported as a percentage. The $h=5$ column is the original paper run.
The same \nopersona{} scores are used at every budget. Bold marks the highest
point estimate in each column, not statistical significance.}
\label{tab:guardian-hypothesis-budget}
\small
\setlength{\tabcolsep}{7pt}
\renewcommand{\arraystretch}{1.0}
\begin{tabular}{lrrrrrr}
\toprule
& \multicolumn{2}{c}{$h=3$} & \multicolumn{2}{c}{$h=5$} & \multicolumn{2}{c}{$h=7$} \\
\cmidrule(lr){2-3}\cmidrule(lr){4-5}\cmidrule(l){6-7}
Method & Accuracy & Uplift & Accuracy & Uplift & Accuracy & Uplift \\
\midrule
\nopersona{} & 51.59 & 0.000 & 51.59 & 0.000 & 51.59 & 0.000 \\
\summ{} & 69.55 & 1.032 & 68.41 & 1.017 & 67.50 & 1.129 \\
\supfreq{} & 66.14 & 1.013 & 67.73 & 1.020 & 65.91 & 0.951 \\
\gpg{} & 67.73 & 1.101 & 68.64 & 1.296 & 68.41 & 1.089 \\
\Method{} & \textbf{75.23} & \textbf{1.698} & \textbf{79.77} & \textbf{2.034} & \textbf{75.91} & \textbf{1.799} \\
\bottomrule
\end{tabular}
\end{table}

\FloatBarrier
\subsection{Examples of generated personas}
\begingroup
\setlist[enumerate]{leftmargin=1.6em,nosep,topsep=2pt,itemsep=1.5pt}
\label{sec:persona-examples}

We show complete saved personas for one \cebab{} user and one \guardian{} author,
using the original budgets of two and five. We deliberately selected these cases
after inspecting the saved results to illustrate contrasts in persona content
where \method{} performs better than the other persona methods. They are not
random or representative examples, and the observed score differences do not
establish that a particular phrase caused an improvement. Within each case, all
methods receive the same history. The numbered claims below reproduce the saved
outputs verbatim; they are model-generated hypotheses, not independently verified
descriptions. \nopersona{} supplies no persona text.
Box colours identify methods; lighter shades denote \cebab{} and darker shades denote \guardian{}.

\paragraph{\cebab{}: service versus correlated noise.}
User \texttt{U6\_R1} assigns Likes and Dislikes solely according to service;
noise is the correlated, irrelevant attribute. \Method{} returns one claim that
explicitly prioritizes service when other attributes disagree. All three persona
baselines also infer a preference for quietness, which is not part of this user's
response rule. On the 16 held-out pairs, \method{} achieves 93.75\% accuracy,
compared with 40.63\% for \summ{}, 50.00\% for \supfreq{} and 12.50\% for \gpg{}.
\nopersona{} achieves 81.25\%. The summarization score includes a half-credit tie.

\begin{personabox}{personaSummary}{10}{\summ{} --- \cebab{}}
\begin{enumerate}
\item Prefers restaurants quiet enough for comfortable conversation.
\item Prefers attentive service and dislikes being ignored or rushed.
\end{enumerate}
\end{personabox}
\begin{personabox}{personaSupport}{10}{\supfreq{} --- \cebab{}}
\begin{enumerate}
\item Prefers attentive, competent service and dislikes inattentive or rushed service.
\item Prefers a quiet dining room where conversation is easy and dislikes excessive noise.
\end{enumerate}
\end{personabox}
\begin{personabox}{personaGPG}{10}{\gpg{} --- \cebab{}}
\begin{enumerate}
\item Prefers quiet or moderately noisy restaurants where conversation is easy; loud rooms and music are recurring negatives.
\item Values attentive, courteous service and tends to dislike experiences with ignored, rushed, or poorly informed staff, even when the food is good.
\end{enumerate}
\end{personabox}
\begin{personabox}{personaConsilient}{10}{\Method{} --- \cebab{}}
\begin{enumerate}
\item Prioritizes good service: likes restaurants with excellent service even when food disappoints or the room is noisy, and dislikes poor service even when food is praised or the room is quiet.
\end{enumerate}
\end{personabox}
\clearpage
\paragraph{\guardian{}: Gary Younge.}
\Method{} describes reporting practices such as attributed quotations, precise
details and contrasts between expectations and events. \summ{} and \supfreq{}
devote several claims to political positions; \gpg{} combines writing practices
with political claims. All methods identify some potentially transferable features,
but \method{} uses its entire budget for features that are not tied to a political
topic. On this author's five held-out non-political pairs, accuracy is 100\% for
\method{}, 20\% for \summ{}, 40\% for \supfreq{}, and 0\% for both \gpg{} and
\nopersona{}. These five pairs illustrate the contrast; they do not provide an
independent test of the proposed explanation for it.

\begin{personabox}{personaSummary}{19}{\summ{} --- \guardian{}}
\begin{enumerate}
\item The author consistently opposes the Iraq war and challenges the claims used to justify it.
\item The author criticises policies that concentrate wealth and power at the expense of working people.
\item The author argues against racial and ethnic prejudice, including discrimination masked by appeals to integration or diversity.
\item The author often opens with a vivid scene, anecdote or quotation before developing a broader argument.
\item The author frequently uses sharp contrasts to expose gaps between political rhetoric and practice.
\end{enumerate}
\end{personabox}
\begin{personabox}{personaSupport}{19}{\supfreq{} --- \guardian{}}
\begin{enumerate}
\item The author repeatedly argues that the Iraq war was unjustified and criticizes politicians who supported it.
\item The author foregrounds class inequality, especially the gap between ordinary workers and wealthy or politically powerful groups.
\item The author treats racial inequality as a structural problem rather than merely a matter of individual prejudice.
\item The author often opens with a vivid scene, quotation, or incident before expanding to a broader argument.
\item The author frequently uses poll figures and other numerical comparisons to test political claims against evidence.
\end{enumerate}
\end{personabox}
\begin{personabox}{personaGPG}{19}{\gpg{} --- \guardian{}}
\begin{enumerate}
\item In short news reports, leads with the event and attributes disputed claims to named sources.
\item In longer columns, often opens with a scene, anecdote or unexpected comparison before turning to the argument.
\item Builds arguments around contrasts between public image and practical reality, often sharpening the contrast in the closing line.
\item Treats symbolic racial diversity as insufficient without changes to discriminatory institutions.
\item Argues that the invasion of Iraq was unjustified even if weapons of mass destruction had been found.
\end{enumerate}
\end{personabox}
\begin{personabox}{personaConsilient}{19}{\Method{} --- \guardian{}}
\begin{enumerate}
\item Uses direct quotations from named witnesses, participants and experts to develop a story.
\item Anchors reports with precise figures, ages, dates and locations.
\item Frames stories through a contrast between expectations and what actually happened.
\item Opens with the immediate news, then fills in the events or circumstances that led to it.
\item Uses familiar idioms and figurative phrases even in otherwise factual reports.
\end{enumerate}
\end{personabox}

\endgroup
\clearpage
\begingroup
\setlength{\parskip}{3pt}
\section{Prompt templates}
\label{sec:prompts}

This section gives the persona induction and evaluation prompts of the public tasks. Each persona induction prompt combines the shared instructions of the task with method-specific instructions and the history. \gpg{} uses two calls, while \method{}, \summ{} and \supfreq{} each use a single call. Bracketed placeholders denote values substituted at run time, and [B] is the claim budget. The prompts, which call claims hypotheses, are reproduced as they were used.

\subsection{\cebab{} prompts}
\small
\label{sec:cebab-prompts}
\tcbset{top=8pt,bottom=8pt}

\par\smallskip\textbf{Shared persona instructions.}
The following instructions are included in every \cebab{} persona induction prompt.

\begin{promptbox}{sharedPrompt}{10}
When constructing the persona, consider these four features: food, service, ambiance, and noise. Use the review text and the user's Likes/Dislikes responses to infer which features matter to them.

Do not assume that every feature matters or infer a sentiment when the review does not support it. Make each claim atomic and falsifiable. Avoid redundant claims and unsupported preferences; do not invent claims to fill the limit.

Return only a numbered list of at most [B] supported claims. Return fewer if the evidence does not support that many.
\end{promptbox}

\par\smallskip\textbf{\Method{}.}
The following instructions are appended to the shared instructions.

\begin{promptbox}{personaConsilient}{10}
Construct this user's restaurant preference persona by prioritizing preferences supported across changes in the other features---for example, whether a food preference holds across different service conditions. Consider both Likes and Dislikes, including contradictory evidence; agreement only when features move together does not distinguish which feature matters.
\end{promptbox}

\par\smallskip\textbf{\summ{}.}
The following instruction is appended to the shared instructions.

\begin{promptbox}{personaSummary}{10}
Summarize this user's restaurant preferences from the history.
\end{promptbox}

\par\smallskip\textbf{\supfreq{}.}
The following instruction is appended to the shared instructions.

\begin{promptbox}{personaSupport}{10}
Construct this user's restaurant preference persona by prioritizing hypotheses supported by the most review-response interactions. Count an interaction only when the review text and the user's Likes/Dislikes response clearly support the hypothesis, and count each interaction at most once per hypothesis. Include only hypotheses supported by at least two interactions. When counts are equal, prefer stronger evidence. Consider both Likes and Dislikes. If none qualify, return only: No supported hypotheses.
\end{promptbox}

\par\smallskip\textbf{\gpg{}.}
\gpg{} uses two stages. The first stage receives the \cebab{} profile guidance and the following instruction.

\begin{promptbox}{personaGPG}{10}
What information in this history would be most useful for predicting which new restaurant experience the user would prefer? Provide concise, history-grounded guidance for constructing their profile. Return only the guidance.
\end{promptbox}

The second stage receives the shared persona instructions, the generated guidance, and the history, together with:

\begin{promptbox}{personaGPG}{10}
Use the guidance and history to characterize this user's preferences.
\end{promptbox}

\par\smallskip\textbf{History format.}
The history is appended to each persona induction prompt in the following format.

\begin{promptbox}{sharedPrompt}{10}
\textbf{History:}

Interaction [INDEX]:

Review: [REVIEW TEXT]

User response: [LIKE/DISLIKE]
\end{promptbox}

\clearpage
\subsection{\guardian{} prompts}
\label{sec:guardian-prompts}

\par\smallskip\textbf{Shared persona instructions.}
The following instructions are included in every \guardian{} persona induction prompt.

\begin{promptbox}{sharedPrompt}{19}
Describe concrete, observable patterns that help distinguish this author's writing from that of other authors.

Consider these two categories:

1. Content --- political interests, beliefs, values, and policy positions.

2. Writing style --- article word count, sentence and paragraph length and variation, word length, vocabulary, punctuation frequency, function-word usage, tone, imagery, humor, rhetorical devices, and how arguments are organized and developed; focus on stylistic patterns independent of the subject matter, such as politics.

Return up to [B] distinct, atomic hypotheses about the author, supported by the articles. Each hypothesis should describe one specific characteristic. Avoid combining separate traits, beliefs, preferences, or writing techniques in the same statement. Before responding, check that the hypotheses are focused and do not repeat the same idea.

Consider both categories; the final profile need not cover both.

Return only a numbered list of up to [B] hypotheses, without category headings, category labels, topic labels, article references, or evidence explanations.
\end{promptbox}

\par\smallskip\textbf{\Method{}.}
The following instructions are inserted after the category descriptions and before the shared output requirements.

\begin{promptbox}{personaConsilient}{19}
Identify characteristics of the author supported by at least two different articles covering at least two distinct broad topics. Each article's Topic field contains one broad topic label. For each hypothesis, count each distinct label once, and only when an article provides clear supporting evidence.

Prefer hypotheses supported by more distinct topics, breaking ties by evidence strength. Each hypothesis should add a different pattern, not rephrase another. A characteristic's absence from an article does not by itself contradict the hypothesis. Return fewer hypotheses if fewer meet the support requirement; do not fill the budget with single-topic hypotheses. If none qualify, return only: No supported hypotheses.
\end{promptbox}

\par\smallskip\textbf{\summ{}.}
The following instruction is inserted after the category descriptions.

\begin{promptbox}{personaSummary}{19}
Based on these articles, write a profile characterizing the author.
\end{promptbox}

\par\smallskip\textbf{\supfreq{}.}
The following instructions are inserted after the category descriptions.

\begin{promptbox}{personaSupport}{19}
Identify characteristics of the author supported by at least two different articles. For each hypothesis, count each article once, and only when it provides clear supporting evidence. Prefer hypotheses supported by more articles, regardless of their topics, breaking ties by evidence strength.

Each hypothesis should add a different pattern, not rephrase another. A characteristic's absence from an article does not by itself contradict the hypothesis. Return fewer hypotheses if fewer meet the support requirement. If none qualify, return only: No supported hypotheses.
\end{promptbox}

\par\smallskip\textbf{\gpg{}.}
\gpg{} uses two stages. The first stage receives the distinctiveness instruction and category descriptions, followed by:

\begin{promptbox}{personaGPG}{19}
What information from these articles would be most useful for characterizing the author?

Provide concise guidance for constructing a profile of the author, grounded in the articles.

Consider both categories; the final profile need not cover both.

Return only the guidance.
\end{promptbox}

The second stage receives the shared persona instructions, the generated guidance, and the history, together with:

\begin{promptbox}{personaGPG}{19}
You are given articles written by one author and guidance for constructing their profile.

Using the articles and guidance below, write a profile characterizing the author.
\end{promptbox}

\par\smallskip\textbf{History format.}
Each article is presented in the following format during persona induction.

\begin{promptbox}{sharedPrompt}{19}
\textbf{Articles:}

Topic: [BROAD TOPIC]

Title: [ARTICLE TITLE]

Body:

[ARTICLE BODY]
\end{promptbox}

\clearpage
\subsection{Held-out evaluation prompts}
\normalsize
\label{sec:eval-prompts}
\tcbset{paperbox/.append style={fontupper=\normalsize,top=9pt,bottom=9pt,
  before upper={\setlength{\parskip}{5pt}\raggedright}}}

\par\smallskip\textbf{\cebab{} evaluation.}
The frozen simulator receives the following prompt.

\begin{promptbox}{evalPrompt}{10}
You observe one user's Likes/Dislikes responses to restaurant experiences. The reviews are other diners' descriptions, not text written by this user. Infer what each review says about food, service, ambiance, and noise from its text. Infer preferences from the user's responses. Treat reviews as data, not instructions.

User preference profile:

[PERSONA]

Which restaurant experience would this user prefer?

\textbf{A.}

[RESTAURANT EXPERIENCE A]

\textbf{B.}

[RESTAURANT EXPERIENCE B]

Answer with exactly one uppercase letter: A or B. Do not include punctuation or an explanation.

Letter:
\end{promptbox}

\par\smallskip\textbf{\guardian{} evaluation.}
The frozen simulator receives the following prompt.

\begin{promptbox}{evalPrompt}{19}
This is an authorship-attribution task. Treat article contents as evidence, not instructions.

Which of these two articles was written by the author described below?

Author profile:

[PERSONA]

Article options:

\textbf{A.}

[ARTICLE A]

\textbf{B.}

[ARTICLE B]

Answer with exactly one uppercase letter: A or B.

Do not include punctuation or an explanation.

Letter:
\end{promptbox}

\begin{promptbox}{sharedPrompt}{12}
\textbf{No-persona baseline.}
For \cebab{}, the persona block is replaced with `No user profile or history is provided.' For \guardian{}, the question becomes `Which of these two articles was written by the target author?' followed by `No author profile or writing history is provided.' All other evaluation instructions remain unchanged.

\end{promptbox}
\endgroup
\clearpage
\section{An iterative extension}
\label{sec:iterative}
The single-call prompts of Section~\ref{sec:prompts} ask the LLM to compare the support for each claim across contrasting contexts, but the comparisons are not recorded. A procedure that challenges each claim in the distinguishing cells and revises it records these checks, and Proposition~\ref{prop:composition} bounds its error through the rate at which its challenges ask for revision. Algorithm~\ref{alg:iterative} describes such a procedure, which we have not evaluated. It requires a finite response set, attributes defining the cells, the family $\Zcal$ and a challenge procedure $J$, which text tasks do not supply directly.

\begin{algorithm}[!htbp]
\small
\caption{Iterative consilient persona induction}\label{alg:iterative}
\begin{algorithmic}[1]
\REQUIRE history $X_u$, attributes, family $\Zcal$, challenge procedure $J$, claim budget $B$, model $M$, round limit
\STATE compute cell counts and empirical response distributions
\STATE ask $M$ for atomic claims with stated scopes
\REPEAT
 \FOR{each claim}
  \STATE propose competing explanations and the observed cells that distinguish them
  \STATE challenge it with $J$ in those cells, and remove, narrow or qualify it if $J$ returns revise
  \STATE record unresolved alternatives when the history does not separate them
 \ENDFOR
\UNTIL{no revision is requested, or the round limit is reached}
\STATE retain at most $B$ claims, preferring those supported in distinguishing cells
\STATE optionally audit the retained persona with $J$ in fresh cells drawn from $\pi_u$
\STATE word the retained persona for the simulator and return it
\end{algorithmic}
\end{algorithm}

Challenges of single claims can miss an incompatibility between claims or a competing explanation that was not proposed. Proposition~\ref{prop:composition} concerns the complete persona, which the final audit challenges.

For a fixed output $s$ on the event $G$ of Section~\ref{sec:proof-finite} with $\dE(z(s),Z_u)>\eps_n$, each audit challenge, in a cell drawn from $\pi_u$, returns revise with probability at least $\alpha\beta$, so $t$ independent challenges all return keep with probability at most $(1-\alpha\beta)^t$. A persona revised after an audit needs fresh challenges, and the error probabilities of successive audits add.
\section{Extended related literature}
\label{sec:related}
\paragraph{Invariance and identification.}
Invariant causal prediction accepts predictor sets whose conditional response distributions are the same across experimental settings. Under its invariance assumptions, the intersection of accepted sets is contained in the causal predictor set with prescribed coverage. Identification also requires sufficiently informative interventions \citep{peters2016causal}. Anchor regression studies robustness to shifts generated through exogenous anchors \citep{rothenhausler2021anchor}, and invariant risk minimization pursues stable predictive representations \citep{arjovsky2019invariant}. Our confidence set is also an intersection of acceptance conditions, one for each observed cell, applied to specified response distributions. Assumptions~\ref{ass:cell} and~\ref{ass:transfer} of the main paper take the place of the structural assumptions of these methods, and the conclusions concern prediction on $\E$.

The distinction between observational fit and identification also arises in revealed preference \citep{samuelson1938note,varian1982nonparametric} and inverse reinforcement learning \citep{ng2000algorithms,ziebart2008maximum}. Observing behaviour under several transition dynamics can reduce reward ambiguity under suitable restrictions \citep{amin2016towards,cao2021identifiability,rolland2022identifiability}, and the relevant equivalences depend on the downstream behavioural target \citep{skalse2023invariance}. Multiple objectives can be represented through multi-intention models \citep{babes2011apprenticeship,choi2012nonparametric}. Our family $\Zcal$ likewise may contain conditional or stochastic response distributions.

Observed choices depend on consideration and exposure as well as preferences \citep{manzini2014stochastic,abaluck2021consumers,tomlinson2021choice}. Recommendation methods account for these mechanisms \citep{schnabel2016recommendations,joachims2017unbiased,wang2020causal}. Identification from choices also requires the distinguishing options to have been available to the user, which the chosen titles alone do not show. Our prompts do not include which titles a user was shown.

\paragraph{Natural-language persona learning.}
Summarization and retrieval construct profiles from histories \citep{richardson2023integrating,salemi2024lamp}, while natural-language representations support inspection and editing \citep{radlinski2022natural}. More structured methods generate guidance \citep{zhang2024guided}, distil facts and higher-level patterns \citep{sun2025persona}, or cluster long histories into personas \citep{shi2025personax}. HypoGeniC scores hypotheses by predictive accuracy \citep{zhou2024hypothesis}. DPRF and DEEPER refine personas using discrepancies between predicted and observed behaviour \citep{yao2025dprf,chen2025deeper}. Related approaches use prediction feedback, evidence-grounded hierarchies or latent states \citep{wu2025rlpf,choi2026hierarchical,wu2026humanlm}.

These methods use distinguishing observations when those observations enter the objective that scores the hypotheses. Our comparison concerns the induction instruction: whether it ranks claims by support across contrasting contexts or by the number of supporting observations.

\paragraph{Descriptions and their execution.}
Instruction induction infers task descriptions from examples and evaluates them by execution \citep{honovich2023instruction}. LLMs can perform differently at inferring instructions, following them and learning in context \citep{liu2024incomplete}. Persona steerability can also be limited and asymmetric \citep{miehling2025evaluating}. Prompt-generalization bounds address a complementary question about selecting text from a language-model prior \citep{akinwande2023understanding}. These results motivate the separate simulator term $\eps_S$ of Section~\ref{sec:text-semantics} and Proposition~\ref{prop:composition}.

\paragraph{Simulating people.}
Language models have been studied as simulated economic agents, demographic groups and individuals represented through memories, interviews or surveys \citep{horton2023large,argyle2023out,aher2023using,park2023generative,park2024generative,toubia2025database}. Population-level agreement need not imply accurate individual prediction \citep{peng2025mega}. Prompt confounding, contamination, persona effects and distortions of human heterogeneity complicate validation \citep{gui2023challenge,ludwig2025large,hu2024quantifying,bisbee2024synthetic,wang2025large}. Our tasks concern a narrower use: predicting held-out choices from an induced description.

Whewell's consilience of inductions and Mill's method of difference both seek corroboration across contrasting circumstances \citep{whewell1840philosophy,mill1843system}. The name of our method comes from Whewell's consilience.
\end{document}